\documentclass{fairmeta}
\usepackage{amsmath}
\usepackage{enumerate} 
\usepackage{bm}
\usepackage{algorithm}
\usepackage{floatflt}
\usepackage{algpseudocode}
\usepackage{multicol}
\usepackage{lineno}
\usepackage{amsfonts}
\usepackage{amsthm}
\usepackage{newtxtt}
\usepackage{algorithm}
\usepackage{colortbl} 
\usepackage{cleveref}
\usepackage{diagbox} 
\usepackage[utf8]{inputenc}
\usepackage{textgreek}
\usepackage{colortbl}
\usepackage{nicematrix}
\usepackage{makecell}
\usepackage{float}
\usepackage{arydshln}
\usepackage{caption}
\usepackage{subcaption}
\definecolor{oursblue}{RGB}{230,240,255}
\usepackage{tcolorbox}
\usepackage{amssymb}
\usepackage{xspace}
\usepackage{wrapfig}
\usepackage{adjustbox}
\usepackage{tabularx}
\usepackage{booktabs}
\usepackage{mathtools}
\usepackage{wrapfig}
\usepackage{amssymb}
\usepackage{graphicx}
\usepackage{pifont}

\newcolumntype{C}{>{\centering\arraybackslash}X}

\usepackage{silence}
\makeatletter
\patchcmd{\wrong@fontshape}{\@gobbletwo}{}{}{}
\makeatother
\definecolor{upColor}{RGB}{17,138,21}
\definecolor{downColor}{RGB}{174,36,67}

\newtheorem{theorem}{Theorem}[]

\newtheorem{remark1}[theorem]{Remark}

\title{Unlocking the Embedding Potential of MLLMs through Causal Reasoning}
\author[1,2,\dagger]{Hang Cheng}
\author[1,3,\dagger]{Xinmeng Zuo}
\author[2,\dagger]{Mingzhou Jiang}
\author[1]{Zhongjiang He}
\author[3]{Tieliang Gong}
\author[2]{Long ZENG}
\author[1,3,*]{Jiang Liu}
\author[1,*]{Hao Sun}
\affiliation[1]{Xingchen AGI Lab, China Telecom Artificial Intelligence Technology (Beijing) Co., Ltd}
\affiliation[2]{Tsinghua University}
\affiliation[3]{Xi'an Jiaotong University}
\date{Dec. 15, 2026}

\begin{document}

\abstract{
Reasoning-enhanced multimodal embedding introduces chain-of-thought (CoT) into multimodal encoding to improve embedding quality. However, the semantic plausibility of a reasoning step does not guarantee incremental discriminative utility, leaving critical deductions difficult to distinguish from redundant elaboration without intervention. Moreover, trajectory-level supervision reinforces these steps collectively, leaving reasoning selection and token-level updates weakly aligned with representation utility. We propose Causal-R1, a causal-intervention-guided framework that connects CoT refinement with fine-grained credit assignment. First, step-level attention masking measures changes in positive alignment to guide the pruning of low-utility reasoning. Constrained local rewriting and full-chain re-encoding construct concise supervision with controlled utility loss. Second, we perturb the final embedding and backtrace the positive-alignment signal to estimate token-level sensitivity. These dependence-based attribution scores redistribute sequence-level advantages, preserving the optimization direction provided by retrieval rewards while adjusting update strength according to token importance. Experiments on MMEB-V2 and MRMR show improved representation quality with shorter reasoning and lower inference latency.
}

\maketitle

\begingroup
\renewcommand{\thefootnote}{\fnsymbol{footnote}}
\footnotetext[1]{\rmfamily\bfseries Corresponding Authors}
\footnotetext[2]{\rmfamily\bfseries Equal Contribution}
\endgroup

  \begingroup
    \centering
    \includegraphics[width=\textwidth,trim=0mm 18mm 0mm 0mm,clip]{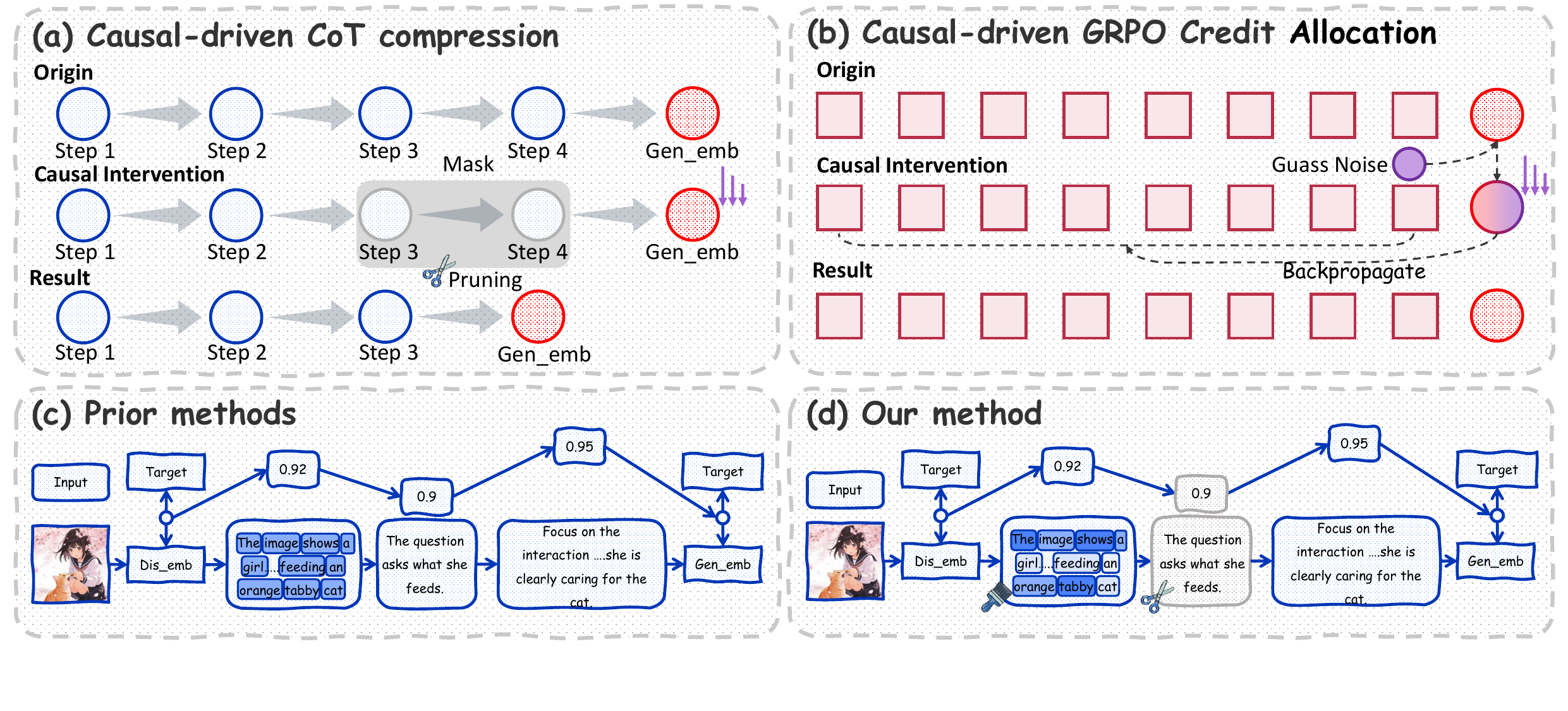}\par
    \vskip -0.5em
    \captionof{figure}{\textbf{Causal-guided reasoning optimization for multimodal embeddings.} \textbf{(a)} Step-level attention masking probes reasoning--representation dependence and guides the removal of redundant steps under a target-alignment constraint. \textbf{(b)} Gaussian perturbations of the final embedding and gradient backtracing estimate token-level sensitivity to redistribute sequence-level advantages during GRPO. \textbf{(c, d)} An illustrative comparison shows how our method removes redundant restatements and assigns token-specific update strengths, directing reasoning and optimization toward representation utility. \texttt{Dis\_emb} and \texttt{Gen\_emb} denote direct and reasoning-conditioned embeddings, respectively. Similarity values are illustrative.}
    \label{fig:teaser}
    \par
  \endgroup
\section{Introduction}
\label{sec:intro}
Unified representation learning aims to map heterogeneous inputs, including text and images, into a shared semantic space, providing a general interface for cross-modal retrieval and knowledge access~\citep{radford2021clip,girdhar2023imagebind,lin2024mmembed}. Early approaches, exemplified by CLIP's dual-encoder architecture and vision--language pretraining frameworks such as BLIP, primarily learn cross-modal representations through image--text alignment~\citep{radford2021clip,li2022blip}. However, conventional encoding paradigms remain limited in compositional semantic modeling and task adaptation when processing instruction-conditioned composite inputs, visual documents with spatial layouts, and videos with temporal structure~\citep{jiang2025vlm2vec,faysse2025colpali,meng2026vlm2vecv2,cui2025tte}.

Recently, embedding methods built on multimodal large language models (MLLMs) have emerged as a prominent direction in unified representation learning~\citep{jiang2024e5v,lin2024mmembed}. VLM2Vec~\citep{jiang2025vlm2vec}, GME~\citep{zhang2024gme}, and subsequent extensions~\citep{meng2026vlm2vecv2,li2026qwen3vlembedding} leverage the instruction-following, compositional understanding, and cross-modal semantic modeling capabilities of a shared backbone to encode text, images, videos, and documents into a unified dense representation space, marking a shift from modality-specific encoding toward unified multimodal representation learning.

Most existing MLLM-based embedding methods retain a discriminative encoding paradigm, treating the backbone as a static feature extractor and constructing representations directly from input hidden states~\citep{jiang2024e5v,jiang2025vlm2vec,zhang2024gme}. Generative embedding methods, exemplified by UME-R1~\citep{lan2025umer1}, introduce chain-of-thought (CoT) into encoding, performing semantic decomposition and explicit reasoning before extracting the final embedding~\citep{cui2025tte,jiang2026embedrl}. This extends embedding learning from static feature encoding to reasoning-driven representation construction~\citep{lan2025umer1,hao2026trace}. However, recent studies~\citep{cui2025tte,wu2026rime,zhang2026twn} identify potential optimization conflicts between contrastive learning and autoregressive generation: jointly optimizing these objectives can weaken the discriminative capacity of generative embeddings.

In prior models such as UME-R1~\citep{lan2025umer1}, embedding tokens may attend predominantly to the original input and relatively little to CoT tokens, suggesting potential shortcut behavior: the model may reproduce the surface form of reasoning without establishing a genuine causal relationship between reasoning and the learned representation~\citep{lanham2023faithfulness}. Linguistic coherence and logical plausibility do not imply a causal contribution to representation discriminability~\citep{turpin2023unfaithful,lanham2023faithfulness,jiang2026reason}. Moreover, forcing reasoning on simple inputs can introduce semantic interference, turning additional computation into overthinking and discriminative degradation~\citep{zhang2026twn,wu2026rime}.

This further exposes a lack of fine-grained causal credit assignment. Supervision dominated by terminal contrastive objectives and ranking rewards evaluates trajectory-level utility, making it difficult to distinguish useful contributions, semantic redundancy, and harmful interference. Since the original input, pretrained priors, and intermediate reasoning jointly determine the final embedding, successful retrieval establishes neither the necessity of CoT nor the utility of every step. Redundant deductions and unsupported semantic completion may be reinforced alongside effective reasoning, converting reasoning budget into semantic drift rather than discriminative gain and degrading representations under overthinking.

We therefore advocate grounding CoT optimization in testable, fine-grained causal utility. Holding the input, reasoning prefix, and evaluation conditions fixed, we intervene on intermediate steps and resample subsequent trajectories, estimating each step's incremental contribution relative to alternative content through the expected change in final discriminative utility. This perspective operationalizes reasoning effectiveness through utility comparisons before and after intervention, enabling process supervision to identify reasoning decisions that affect representation quality and distinguish useful deductions, ineffective repetition, and harmful expansion. Through this causal credit assignment, we aim to learn input-grounded, nonredundant CoT that consistently provides discriminative increments, allowing reasoning computation to serve unified representation optimization more effectively.

Furthermore, we anchor attribution in the final embedding's alignment with positive targets, using output perturbations and gradient backtracing to estimate token-level representation sensitivity and redistribute sequence-level advantages. This mechanism preserves the global optimization direction provided by retrieval rewards while adjusting update strength according to each token's local influence on the representation, directly connecting representation evaluation with process optimization.

We evaluate Causal-R1 on MMEB-V2 and MRMR. On MMEB-V2, causal-driven GRPO improves the aggregate score by $0.9$ points over uniform-credit GRPO. Causal CoT compression provides concise supervision for efficient inference, with the final model reducing encoding time by $16.1\%$ relative to standard SFT. Our contributions are as follows:

\begin{itemize}
\item \textbf{Causal-Driven CoT Compression.} We introduce pruning and local rewriting guided by step-masking effects, constructing concise supervision.
\item \textbf{Causal-Credit GRPO.} We combine embedding perturbations with gradient attribution to redistribute sequence advantages, converting trajectory-level retrieval feedback into representation-grounded token credit.
\item \textbf{Joint Quality--Efficiency Gains.} Experiments on MMEB-V2 show improved representation quality together with reduced encoding latency.
\end{itemize}

\section{Related Works}
\label{sec:related}
\noindent\textbf{Multimodal Embedding Models.}
Visual--semantic learning evolved from label transfer and hard-negative ranking~\citep{frome2013devise,faghri2018vsepp} to CLIP and ALIGN's scalable contrastive dual encoders for transfer and zero-shot recognition~\citep{radford2021clip,jia2021align}, further refined through locked-image tuning, sigmoid objectives, data curation, and training recipes~\citep{zhai2022lit,zhai2023siglip,xu2024metaclip,sun2023evaclip}. BLIP and CoCa combine alignment and generative supervision~\citep{li2022blip,yu2022coca}, while ImageBind and LanguageBind extend modality coverage~\citep{girdhar2023imagebind,zhu2024languagebind}. MLLM-based E5-V, VLM2Vec, and GME support instruction-conditioned encoding~\citep{jiang2024e5v,jiang2025vlm2vec,zhang2024gme}; MM-Embed mitigates modality bias through hard-negative mining~\citep{lin2024mmembed}; and UniME variants add teacher distillation and multimodal-judge supervision~\citep{gu2025unime,gu2025unimev2}. ColPali and jina-embeddings-v4 explore multi-vector embeddings~\citep{faysse2025colpali,gunther2025jinav4}, while VLM2Vec-V2 and Qwen3-VL-Embedding support videos and visual documents~\citep{meng2026vlm2vecv2,li2026qwen3vlembedding}. These advances strengthen multimodal alignment, laying the foundation for reasoning-enhanced embeddings.

\noindent\textbf{Reasoning-Enhanced Multimodal Embeddings.}
UME-R1 and Think Then Embed explore CoT-conditioned representation learning by unifying reasoning and encoding within a shared model and decoupling them across separate models, respectively~\citep{lan2025umer1,cui2025tte}. Embed-RL promotes evidence-traceable reasoning~\citep{jiang2026embedrl}; ELVA refines ranking rewards with negative hierarchies and similarity margins~\citep{liu2026elva}; and MOON3.0 strengthens fine-grained representations for product retrieval~\citep{wu2026moon3}. MMEmb-R1, TWN, and TRACE adaptively allocate computation by selectively invoking or bypassing CoT~\citep{wang2026mmembr1, zhang2026twn,hao2026trace}. RIME combines retrieval-friendly rewriting with cross-mode alignment~\citep{wu2026rime}, while PLUME and LaME explore continuous latent reasoning, respectively~\citep{he2026plume,wu2026lame}. These advances enhance reasoning over heterogeneous multimodal inputs, enabling embeddings to capture complex semantic relationships.

\noindent\textbf{Causal Reasoning in MLLMs.}
CoT prompting, self-consistency, and structured search support explicit reasoning~\citep{wei2022cot,kojima2022zeroshot,wang2023selfconsistency,yao2023tot}, while verifiable outcome rewards, step supervision, and progress measured by changes in future answer success guide optimization~\citep{deepseek2025r1,lightman2024verify,wang2023mathshepherd,setlur2024progress}. Fluent CoTs can nevertheless obscure prediction mechanisms, motivating perturbation-based faithfulness analysis~\citep{turpin2023unfaithful,lanham2023faithfulness}. Causal methods mitigate knowledge bias through front-door adjustment~\citep{wu2024decot}, complete or prune steps through necessity and sufficiency analysis~\citep{yu2025causalcot}, and support correction and credit assignment through localized interventions and intervention-validated information-flow hubs, respectively~\citep{yang2026int,dong2026flowtracer}. In MLLMs, visual inspection and perception-aware policy optimization strengthen dependence on visual evidence~\citep{wang2025pixelreasoner,wang2025papo,yu2026cfpo}. Our method extends intervention-guided analysis to multimodal embeddings, connecting CoT compression and token credit assignment to reasoning's influence on the final representation.

\section{Method}

\subsection{Preliminaries and Overview}
\label{sec:overview}

\noindent\textbf{Preliminaries.}
Given an instruction-conditioned multimodal input $x$, a shared backbone produces a direct embedding $z_{\theta}^{D}(x)$ at \texttt{<disc\_emb>} and a generative embedding $z_{\theta}^{G}(x,C)$ at \texttt{<gen\_emb>} after a reasoning trace $C=(s_1,\ldots,s_T)$. Both embeddings are $\ell_2$-normalized, and retrieval candidates are ranked by dot-product similarity. For a query $q$ with annotated positive $d^{+}$, we aim to improve representation quality through reasoning while reducing redundant computation.

\begin{figure}[t]
  \centering
  \includegraphics[
    width=\textwidth,
    trim=0mm 0mm 0mm 0mm,
    clip
  ]{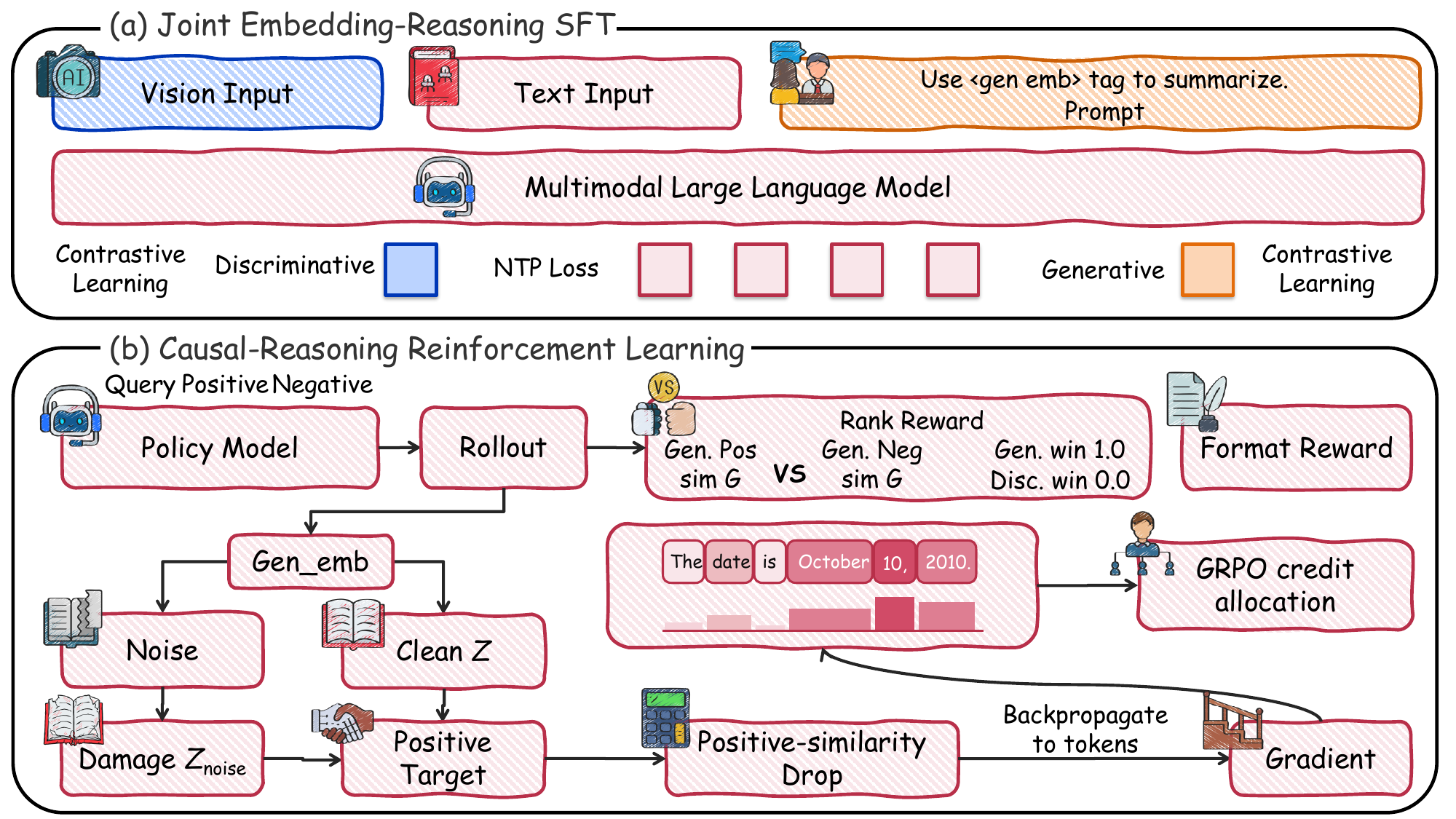}
\caption{\textbf{Overview of our training framework.} (a) Joint SFT combines contrastive supervision of discriminative and generative embeddings with autoregressive learning on refined CoT traces. (b) Causal-credit GRPO integrates format and retrieval rewards with token-level credit assignment. We perturb the final generative embedding with Gaussian noise and trace the positive-alignment signal back to reasoning tokens through gradient attribution. The resulting weights redistribute sequence-level advantages, preserving their optimization direction while adjusting update strength according to token sensitivity.}
\label{fig:framework}
\end{figure}

\noindent\textbf{Overview.}
As illustrated in Figure~\ref{fig:framework}, our framework connects supervision refinement and policy optimization through two intervention-guided components. Step-level attention interventions prioritize edits to supervised CoTs, while verification of the complete edited chain retains shorter traces with controlled alignment loss. The refined traces then support joint SFT of direct embeddings, generative embeddings, and autoregressive reasoning. During reinforcement learning, embedding perturbations and gradient attribution estimate token sensitivity to guide credit assignment, while sequence advantages determine the update direction.

\subsection{Causal-Driven CoT Compression}
\label{sec:cot_refinement}
\begin{figure}[t]
  \centering
  \includegraphics[width=0.5\linewidth]{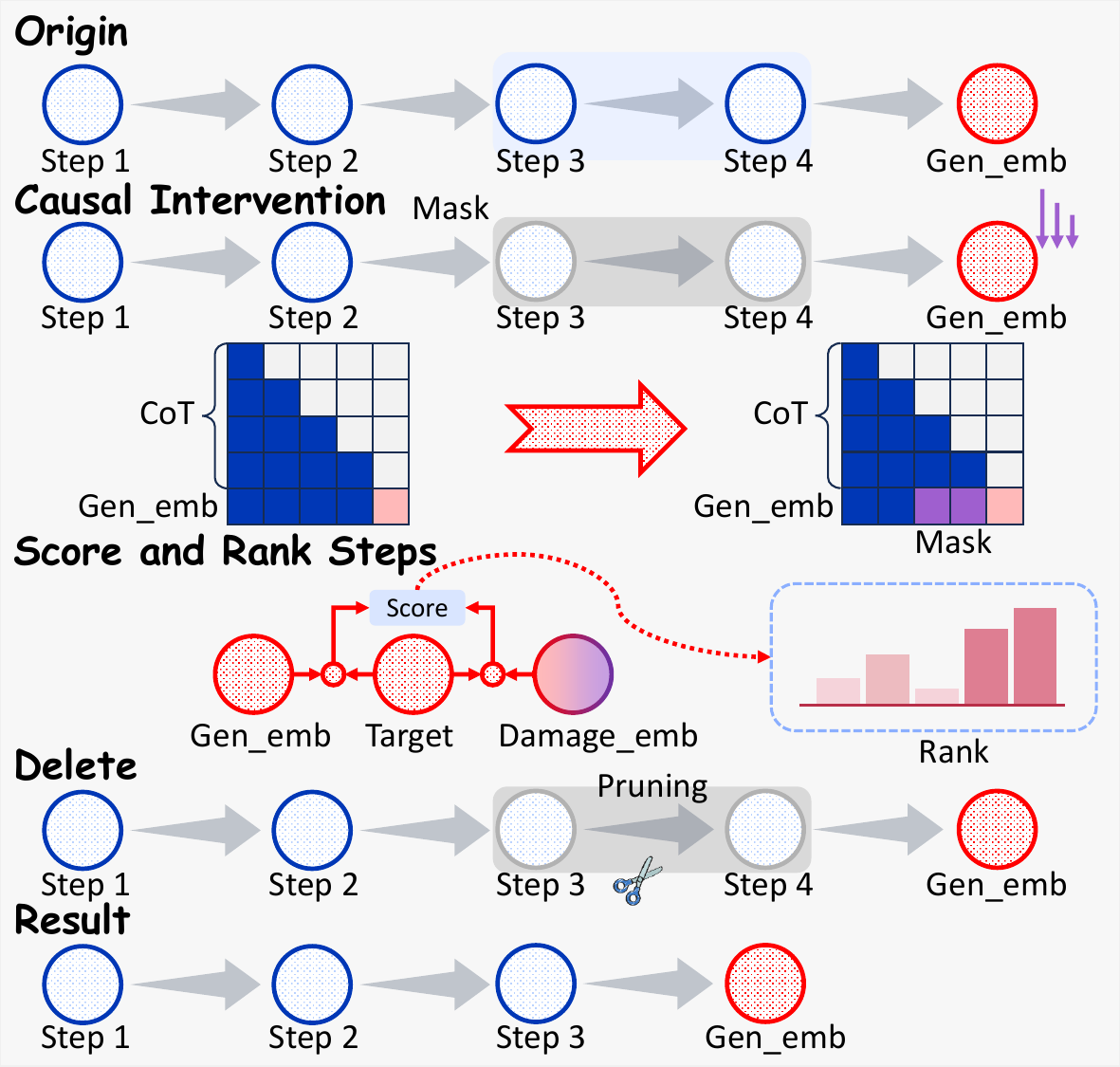}
  \caption{Causal-driven CoT compression pipeline.}
  \label{fig:cot_compression}
\end{figure}

We refine supervised reasoning traces by removing low-utility steps while bounding the loss in positive alignment, as illustrated in Figure~\ref{fig:cot_compression}. Given a query $q$, its positive $d^{+}$, and a CoT $C$, we define the refinement utility as
\begin{equation}
U(C)=z_{\theta}^{G}(q,C)^{\top}z_{\theta}^{D}(d^{+}).
\end{equation}
The backbone remains frozen throughout data refinement, and the positive embedding is computed once and reused across all interventions and editing proposals.

\noindent\textbf{Interventional proposal prioritization.}
We first estimate each step's incremental contribution by blocking attention from subsequent positions to that step across all language-model layers and attention heads:
\begin{equation}
\Delta_t^{\mathrm{mask}}=U(C)-U(C;\operatorname{mask}(s_t)).
\end{equation}
The intervention preserves the input sequence and fixes the remaining reasoning text; consequently, $\Delta_t^{\mathrm{mask}}$ measures the contribution of accessing $s_t$ conditional on the retained context. Negative scores identify steps whose suppression improves positive alignment, whereas near-zero scores identify potential redundancy. We therefore prioritize candidates in ascending order of $\Delta_t^{\mathrm{mask}}$. Crucially, deleting a step also changes sequence length, positional encoding, and subsequent contextualization. The mask score thus guides proposal selection, while the effect of each proposed edit is established through a separate forward pass.

\noindent\textbf{Deletion with constrained local rewriting.}
For each selected step, we construct a proposal by deleting its corresponding text span from the current CoT. Direct deletion is retained whenever the remaining reasoning is coherent. When deletion disrupts anaphoric references, discourse transitions, or explicit dependencies between retained steps, we use the frozen backbone as a constrained local editor to repair neighboring spans. The editor receives the query, current CoT, and designated deletion, and is instructed to restore continuity through minimal edits while preserving retained facts and step order. Proposals that introduce new factual claims, restore deleted content, or require substantive reconstruction are rejected.

\noindent\textbf{Verification under cumulative edits.}
After each deletion or local rewrite, we re-encode the complete candidate CoT using the original SFT preprocessing, preserving query instructions, visual inputs, answer segments, and embedding markers. We accept an edit only if it reduces the reasoning token count, satisfies format, coherence, and editing constraints, and limits the positive-alignment loss relative to the original CoT to $\varepsilon$, i.e., $U(\widetilde C)\geq U(C)-\varepsilon$. Using the original utility as a fixed reference prevents small degradations from accumulating across accepted edits. We scan steps once in the order determined by their original mask scores, applying each proposal to the currently accepted chain. Accepted edits update the chain, while rejected edits leave it unchanged. Thus, mask scores guide proposal selection, whereas acceptance depends on re-encoding the complete edited chain, accounting for interactions among edits.

\subsection{Joint Optimization of Reasoning and Embedding}
\label{sec:sft}
We formulate supervised fine-tuning as the joint optimization of two complementary representation views and an autoregressive reasoning objective. The pre-reasoning view captures instruction-conditioned semantics directly from the input, whereas the post-reasoning view incorporates the intermediate computation expressed by the CoT. Supervising both views in the retrieval space anchors representation learning to discriminative semantics while allowing reasoning-conditioned refinement.

Consider a mini-batch of paired inputs
$\mathcal{B}=\{(x_i,y_i,c_i)\}_{i=1}^{B}$, where $x_i$ denotes an instruction-conditioned multimodal query, $y_i$ its positive target, and $c_i$ the reference reasoning trajectory. From the shared backbone, we extract two normalized representations at the designated embedding positions:
\begin{equation}
    \mathbf{z}_i^{D}
    = \operatorname{norm}\!\left(f_{\theta}^{D}(x_i)\right),
    \qquad
    \mathbf{z}_i^{G}
    = \operatorname{norm}\!\left(f_{\theta}^{G}(x_i,c_i)\right),
\end{equation}
where $D$ and $G$ denote the pre- and post-reasoning readouts, respectively. Let $\mathbf{v}_j^{b}$ be the normalized candidate representation used by branch $b\in\{D,G\}$. Each branch is independently supervised against the positive target and in-batch negatives:
\begin{equation}
    \mathcal{L}_{\mathrm{con}}^{b}
    = -\frac{1}{B}
    \sum_{i=1}^{B}
    \log
    \frac{
        \exp\!\left(
            \langle \mathbf{z}_i^{b},\mathbf{v}_i^{b}\rangle/\tau
        \right)
    }{
        \sum_{j=1}^{B}
        \exp\!\left(
            \langle \mathbf{z}_i^{b},\mathbf{v}_j^{b}\rangle/\tau
        \right)
    },
    \quad b\in\{D,G\},
\end{equation}

where $\tau$ is the temperature. The pre-reasoning objective establishes a direct discriminative anchor, while the post-reasoning objective shapes the geometry of reasoning-conditioned representations through target--negative separation. Together, they preserve retrieval supervision at both stages of semantic computation.

For a reference trajectory $c_i=(c_{i,1},\ldots,c_{i,T_i})$, we apply standard teacher-forced next-token prediction:
\begin{equation}
    \mathcal{L}_{\mathrm{CoT}}
    =
    -\frac{1}{\sum_{i=1}^{B}T_i}
    \sum_{i=1}^{B}
    \sum_{t=1}^{T_i}
    \log p_{\theta}
    \left(c_{i,t}\mid x_i,c_{i,<t}\right).
\end{equation}
Only reasoning tokens contribute to this cross-entropy objective. This supervision transfers the semantic decomposition and inferential structure of the reference trajectories, while the post-reasoning contrastive objective evaluates their resulting representations in the retrieval space.

The complete SFT objective is
\begin{equation}
    \mathcal{L}_{\mathrm{SFT}}
    =
    \lambda_D\mathcal{L}_{\mathrm{con}}^{D}
    +
    \lambda_G\mathcal{L}_{\mathrm{con}}^{G}
    +
    \lambda_{\mathrm{CoT}}\mathcal{L}_{\mathrm{CoT}},
\end{equation}
where the coefficients balance representation discrimination and reasoning imitation. All three objectives jointly update the shared model parameters. This formulation couples linguistic supervision of intermediate reasoning with geometric supervision of its representation readout, establishing complementary pathways for direct semantic encoding and reasoning-conditioned retrieval.

\begin{table*}[t]
\centering
\caption{Comparison of baseline methods on MMEB-V2. Given the diversity of model backbones, we aggregate results by model size. Models with 2B--3B parameters are categorized as small, while those with 4B--7B parameters are categorized as medium. Methods using dual models or additional data are listed separately. $\dagger$ indicates that for the TTE model, we adopt the student variant to ensure a fair comparison without relying on a large external teacher model. Metrics are abbreviated as follows: CLS (classification), QA (question answering), RET (retrieval), GD (grounding), MRET (moment retrieval), VDR (ViDoRe), VR (VisRAG), and OOD (out-of-domain).}
\label{tab:main_results}
\small
\setlength{\tabcolsep}{3pt}
\renewcommand{\arraystretch}{1.05}
\begin{adjustbox}{max width=\textwidth}
\begin{tabular}{@{}ll*{16}{c}@{}}
\toprule
\multirow{2}{*}{Model} & \multirow{2}{*}{Backbone} & \multicolumn{5}{c}{Image} & \multicolumn{5}{c}{Video} & \multicolumn{5}{c}{VisDoc} & \multirow{2}{*}{All} \\
\cmidrule(lr){3-7}\cmidrule(lr){8-12}\cmidrule(lr){13-17}
& & CLS & QA & RET & GD & Overall & CLS & QA & RET & MRET & Overall & VDRv1 & VDRv2 & VR & OOD & Overall & \\
\midrule
\multicolumn{18}{c}{\textit{Methods with Dual Models or Additional Data}} \\
\midrule
TTE$_s^\dagger$ & Qwen3-VL-2B & 67.9 & 66.6 & 70.2 & 84.1 & 70.1 & 47.3 & 49.1 & 34.4 & 33.2 & 32.1 & 77.5 & 53.2 & 83.2 & 41.1 & 68.8 & 63.1 \\
RzenEmbed-v1 & Qwen2-VL-2B & 65.3 & 61.7 & 73.8 & 77.9 & 68.5 & 45.6 & 47.5 & 38.3 & 36.7 & 42.6 & 87.0 & 57.6 & 85.4 & 43.3 & 74.4 & 64.4 \\
Embed-RL & Qwen3-VL-2B & 62.8 & 67.9 & 68.6 & 90.4 & 69.2 & 57.0 & 55.9 & 45.1 & 49.4 & 52.1 & 79.9 & 52.0 & 84.6 & 65.7 & 74.1 & 66.8 \\
Embed-RL & Qwen3-VL-4B & 63.7 & 70.5 & 71.3 & 91.4 & 70.1 & 57.6 & 58.4 & 45.1 & 49.5 & 53.0 & 80.2 & 53.4 & 84.9 & 67.1 & 74.7 & 68.1 \\
TTE$_s^\dagger$ & Qwen2-VL-7B & 69.7 & 72.4 & 74.0 & 90.6 & 74.2 & 49.1 & 60.6 & 36.4 & 37.2 & 46.8 & 84.1 & 62.7 & 91.9 & 47.6 & 76.4 & 68.6 \\
RzenEmbed-v1 & Qwen2-VL-7B & 69.8 & 68.7 & 76.8 & 85.7 & 73.6 & 52.8 & 56.2 & 41.9 & 41.8 & 48.9 & 89.5 & 60.8 & 87.9 & 44.4 & 76.8 & 68.9 \\
\midrule
\multicolumn{18}{c}{\textit{Small-size Models}} \\
\midrule
GME & Qwen2-VL-2B & 54.4 & 29.9 & 66.9 & 55.5 & 51.9 & 34.9 & 42.0 & 25.6 & 32.4 & 33.9 & \textbf{86.1} & \underline{54.0} & \textbf{82.5} & 43.1 & \textbf{72.7} & 54.1 \\
ColPali-V1.3 & PaliGemma-3B & 40.3 & 11.5 & 48.1 & 40.3 & 34.9 & 26.7 & 37.8 & 21.6 & 25.5 & 28.2 & \underline{83.6} & 52.0 & 81.1 & 43.1 & 71.0 & 44.4 \\
VLM2Vec & Qwen2-VL-2B & 58.7 & 49.3 & 65.0 & 72.9 & 59.7 & 33.4 & 30.5 & 20.6 & 33.0 & 29.0 & 49.8 & 13.5 & 51.8 & 33.5 & 41.6 & 47.0 \\
VLM2Vec-V2 & Qwen2-VL-2B & 62.9 & 56.3 & \underline{69.5} & 77.3 & 64.9 & 39.3 & 34.3 & 28.8 & 38.5 & 34.9 & 75.5 & 44.9 & 79.4 & 39.4 & 65.4 & 58.0 \\
UME-R1 & Qwen2-VL-2B & 64.8 & 62.8 & 67.6 & 77.2 & 66.6 & 44.3 & 51.2 & 32.9 & 39.7 & 42.2 & 72.4 & 46.2 & 79.2 & 37.2 & 63.9 & 60.1 \\
PLUME & Qwen2-VL-2B & \underline{66.5} & 59.2 & 67.6 & 79.7 & 66.3 & 45.0 & 52.3 & 33.5 & \textbf{46.7} & \underline{44.1} & 72.1 & 49.8 & 78.1 & \underline{57.4} & 67.5 & 61.6 \\
RIME & Qwen2-VL-2B & \textbf{67.9} & \underline{64.4} & \textbf{69.8} & \underline{82.1} & \underline{69.1} & \underline{48.0} & 52.1 & 33.6 & 39.2 & 43.7 & 76.4 & 51.4 & \underline{81.7} & \textbf{63.9} & 71.4 & \underline{64.1} \\
PILOT & Qwen2-VL-2B & 65.2 & 63.8 & 69.0 & 78.1 & 67.5 & 47.7 & \textbf{58.3} & \underline{34.8} & 40.8 & \textbf{45.9} & 80.6 & 51.9 & \textbf{82.5} & 42.1 & 69.9 & 63.3 \\
\rowcolor{oursblue}
\textbf{Causal-R1} & Qwen2-VL-2B & 64.5 & \textbf{68.1} & 68.9 & \textbf{88.9} & \textbf{70.0} & \textbf{56.3} & \underline{52.8} & \textbf{47.6} & \underline{42.5} & 43.7 & 74.1 & \textbf{56.0} & 78.9 & 48.3 & \underline{72.5} & \textbf{64.4} \\
\midrule
\multicolumn{18}{c}{\textit{Medium-size Models}} \\
\midrule
GME & Qwen2-VL-7B & 57.7 & 34.7 & 71.2 & 59.3 & 56.0 & 37.4 & 50.4 & 28.4 & 38.2 & 38.6 & \textbf{89.4} & \underline{55.6} & 85.0 & \underline{44.4} & \textbf{75.2} & 57.8 \\
LamRA & Qwen2-VL-7B & 59.2 & 26.5 & 70.0 & 62.7 & 54.1 & 39.3 & 42.6 & 24.3 & 34.6 & 35.2 & 22.0 & 11.5 & 37.4 & 21.0 & 23.9 & 40.4 \\
LamRA & Qwen2.5-VL-7B & 51.7 & 34.1 & 66.9 & 56.7 & 52.4 & 32.9 & 42.6 & 23.2 & 37.6 & 33.7 & 56.3 & 33.3 & 58.2 & 40.1 & 50.2 & 47.4 \\
VLM2Vec & Qwen2-VL-7B & 62.7 & 56.9 & 69.4 & 82.2 & 65.5 & 39.1 & 30.0 & 29.0 & 40.6 & 34.0 & 56.9 & 9.4 & 59.1 & 38.1 & 46.4 & 52.3 \\
CAFe & LLaVA-OV-7B & 63.6 & 61.7 & 69.1 & \textbf{87.6} & 67.6 & 35.8 & 58.7 & 34.4 & 39.5 & 42.4 & 70.7 & 49.6 & 79.5 & 38.1 & 63.9 & 60.6 \\
UME-R1 & Qwen2-VL-7B & 67.1 & 69.2 & 71.9 & 84.9 & 71.3 & 48.6 & 60.7 & \underline{38.2} & 39.3 & 47.5 & 75.7 & 50.5 & 83.7 & 37.6 & 67.1 & 64.5 \\
PILOT & Qwen2-VL-7B & \underline{68.7} & \underline{70.2} & \textbf{73.2} & \underline{87.2} & \underline{72.7} & \underline{50.1} & \textbf{62.8} & \textbf{40.2} & \textbf{41.4} & \textbf{49.4} & \underline{83.6} & \textbf{60.8} & \underline{85.1} & 43.3 & 73.5 & \underline{67.6} \\
\rowcolor{oursblue}
\textbf{Causal-R1} & Qwen2-VL-7B & \textbf{70.3} & \textbf{71.2} & \underline{72.5} & 85.8 & \textbf{73.0} & \textbf{52.1} & \underline{61.5} & 37.9 & \underline{41.1} & \underline{48.9} & 80.2 & 55.1 & \textbf{85.8} & \textbf{66.4} & \underline{75.1} & \textbf{68.1} \\
\bottomrule
\end{tabular}
\end{adjustbox}
\end{table*}

\subsection{Reinforcement Learning with Causal-Credit}
Successful retrieval does not establish that the generated reasoning contributes to the final representation: the model may rely primarily on the original input while producing plausible but ineffective reasoning. Broadcasting a terminal reward uniformly across tokens further reinforces useful evidence, redundant descriptions, and semantic interference together. We therefore introduce intervention-guided credit assignment to connect token-level policy updates with the dependence of embedding--positive alignment on the generated reasoning.

\noindent\textbf{Intervening on the reasoning outcome.}
For each input, we sample $G$ responses and obtain their normalized final embeddings. We retain the retrieval reward combining format validity, positive--negative separation, and improvement over the direct-embedding gap, and normalize rewards within each group to obtain the sequence advantage $A_i$.

To probe the pathway from reasoning tokens to the embedding outcome, we perturb the final embedding while keeping the generated trajectory and positive representations fixed:
\begin{equation}
\begin{aligned}
\tilde z_i
&=\operatorname{norm}(z_i+\epsilon_i),
\quad \epsilon_i\sim\mathcal N(0,\sigma^2 I/d),\\
\Delta_i
&=\operatorname{sg}(z_i^\top\bar d^{+})
-\tilde z_i^\top\operatorname{sg}(\bar d^{+}),
\end{aligned}
\end{equation}
where $z_i$ is the normalized embedding, $\bar d^{+}$ is the mean normalized embedding of the corresponding positive responses, and $\operatorname{sg}$ denotes stop-gradient. The perturbation probes the local stability of positive alignment without requiring additional reasoning rollouts.

\noindent\textbf{Tracing token-level credit.}
We trace the alignment signal backward through the reasoning-to-embedding computation. For token input embedding $e_{i,t}$, its attribution is
\begin{equation}
c_{i,t}
=
\left|
\left\langle
\nabla_{e_{i,t}}\Delta_i,\ e_{i,t}
\right\rangle
\right|.
\end{equation}
Gradient $\times$ input attribution measures sensitivity to local scaling of each token representation, providing a tractable proxy for dependence between reasoning and the final embedding rather than a direct estimate of token deletion effects. Since absolute scores do not distinguish beneficial from harmful tokens, they control update strength, while the sequence advantage determines update direction.

We use normalized attribution weights to assign stronger updates to tokens with greater embedding sensitivity while preserving the mean sequence advantage. Weighting applies only to valid generated tokens before the final embedding token, excluding the direct embedding marker. Other positions and responses with constant attribution scores retain uniform weights.

\noindent\textbf{Causal-credit policy optimization.}
We redistribute the sequence advantage as $w_{i,t}A_i$ and optimize
\begin{equation}
\begin{aligned}
\mathcal L_{\mathrm{RL}}
&=
\mathbb E_i\!\left[
\frac{1}{T_i}\sum_{t=1}^{T_i}
\Bigl(
-\min\bigl\{
r_{i,t}w_{i,t}A_i, \right.\\
&\qquad\left.
\operatorname{clip}(r_{i,t},1-\epsilon_l,1+\epsilon_h)
w_{i,t}A_i
\bigr\}
+\beta\,\mathrm{KL}_{i,t}
\Bigr)
\right].
\end{aligned}
\end{equation}
where $r_{i,t}$ is the current-to-old policy probability ratio and $\mathrm{KL}_{i,t}$ regularizes the policy against a fixed reference. Thus, influential tokens receive stronger reinforcement for positive-advantage trajectories and stronger suppression for negative-advantage trajectories. We detach attribution weights during optimization and apply the objective symmetrically to query and target responses.

\section{Experiments}
\begin{table*}[t]
\centering
\caption{Results on the MRMR benchmark across 11 subtasks grouped into Knowledge (Art, Medicine, Science, and Humanities), Theorem (Mathematics, Physics, Engineering, and Business), and Contradiction (Negation, Design, and Traffic). We report nDCG@10 for all subtasks except Negation, which uses Hit@1. All denotes the macro-average over the 11 subtasks.}
\label{tab:reasoning_benchmark}
\small
\setlength{\tabcolsep}{4pt}
\renewcommand{\arraystretch}{1.10}
\begin{tabularx}{\textwidth}{@{}ll*{12}{>{\centering\arraybackslash}X}@{}}
\toprule
\multirow{2}{*}{Model} & \multirow{2}{*}{Backbone} & \multicolumn{4}{c}{Knowledge} & \multicolumn{4}{c}{Theorem} & \multicolumn{3}{c}{Contradiction} & \multirow{2}{*}{All} \\
\cmidrule(lr){3-6}\cmidrule(lr){7-10}\cmidrule(lr){11-13}
& & Art & Med. & Sci. & Hum. & Math & Phy. & Eng. & Bus. & Neg. & Des. & Tra. & \\
\midrule
EVA-CLIP & EVA-ViT-0.4B & 10.2 & 13.5 & 26.1 & 12.9 & 6.2 & 10.5 & 9.3 & 11.7 & 8.5 & 4.4 & 5.4 & 10.8 \\
OpenCLIP & ViT-G/14-1B & 56.0 & 17.9 & 33.2 & 22.0 & 5.7 & 5.0 & 7.0 & 9.7 & 13.0 & 8.1 & 12.4 & 17.3 \\
VISTA & Qwen2-VL-2B & 21.3 & 27.8 & 32.6 & 17.0 & 18.8 & 17.1 & 17.3 & 28.6 & \underline{20.0} & 20.2 & 9.4 & 20.9 \\
ColPali & PaliGemma-3B & 36.1 & 29.9 & 42.7 & 29.2 & 5.7 & 14.8 & 12.0 & 24.6 & \textbf{28.5} & 19.4 & 18.2 & 23.7 \\
E5-V & LLaVA-Next-8B & 25.1 & 11.7 & 16.6 & 10.8 & 2.1 & 3.4 & 2.5 & 5.2 & 11.5 & 3.7 & 2.1 & 8.6 \\
VLM2Vec & Qwen2-VL-7B & 53.5 & 22.4 & 36.7 & 24.0 & 2.1 & 2.8 & 2.8 & 2.9 & 11.5 & 5.6 & 18.3 & 18.1 \\
GME & Qwen2-VL-7B & 54.3 & 40.1 & 46.8 & 45.6 & 28.8 & 36.0 & 30.2 & 45.1 & 15.0 & 26.3 & 29.6 & 36.2 \\
MM-Embed & NV-Embed-8B & 65.6 & 53.0 & 63.5 & 62.8 & 23.6 & 30.8 & 27.4 & 44.9 & 7.0 & 23.8 & 34.9 & 39.8 \\
Ops-MM-Embed & Qwen2-VL-7B & \textbf{79.3} & 52.5 & 70.0 & 67.8 & 27.7 & 39.5 & 30.1 & \underline{52.3} & 8.0 & 55.9 & \textbf{45.8} & 48.1 \\
Embed-RL & Qwen3-VL-4B & 73.5 & 53.1 & 60.5 & 69.8 & \textbf{32.9} & \textbf{45.6} & 35.1 & \textbf{52.6} & 6.0 & 54.3 & 31.7 & 46.8 \\
UME-R1 & Qwen2-VL-7B & \underline{77.8} & 55.7 & 72.9 & 64.1 & 27.2 & 39.2 & 32.2 & 47.8 & 7.5 & 61.9 & \underline{41.7} & 48.0 \\
LaME & Qwen2-VL-7B & 73.4 & 58.2 & \textbf{73.8} & 65.6 & 29.5 & \underline{44.4} & \textbf{36.4} & 52.2 & 8.5 & \textbf{64.9} & 40.9 & 49.8 \\
RIME & Qwen2-VL-7B & 76.8 & \underline{58.5} & \underline{73.6} & \underline{71.4} & 29.2 & 43.0 & 35.6 & 51.8 & 8.5 & \underline{64.1} & 39.5 & \underline{50.2} \\
\rowcolor{oursblue}
\textbf{Causal-R1} & Qwen2-VL-7B & 77.1 & \textbf{58.7} & 73.5 & \textbf{71.8} & \underline{29.8} & 43.4 & \underline{35.9} & 52.1 & 8.4 & 64.0 & 39.9 & \textbf{50.4} \\
\bottomrule
\end{tabularx}
\end{table*}

\subsection{Experiment Setup}
\noindent\textbf{Datasets.}
We train on MMEB-Train and evaluate on MMEB-V2~\citep{meng2026vlm2vecv2} and MRMR~\cite{zhang2026mrmr}. MMEB-V2 covers 78 classification, VQA, retrieval, and grounding tasks, evaluated using Hit@1 for image/video tasks and NDCG@5 for visual documents. MRMR assesses reasoning-intensive retrieval across knowledge, theorem, and contradiction tasks, using NDCG@10 except for negation (Hit@1).

\noindent\textbf{Implementation Details.}
We use Qwen2-VL-2B-Instruct and Qwen2-VL-7B-Instruct as backbones. Joint SFT runs for one epoch on approximately $1.5$M samples, comparable in scale to UME-R1 and VLM2Vec-V2~\citep{lan2025umer1,meng2026vlm2vecv2}, with an effective batch size of $512$ via gradient accumulation and a learning rate of $5\times10^{-5}$. Causal RL uses GRPO for one epoch on approximately $15$K samples equally drawn from the three modalities, with group size $K=8$, $\alpha=0.2$, and $\beta=0.04$. All experiments run on $16$ A800 GPUs.

\subsection{Comparison to State-of-the-Art Methods.}
We compare against a broad set of multimodal embedding models, including classical MLLM-based models such as GME \citep{zhang2024gme}, ColPali \citep{faysse2025colpali}, VLM2Vec \citep{jiang2025vlm2vec}, and VLM2Vec-V2 \citep{meng2026vlm2vecv2}; recent methods like LamRA \citep{liu2025lamra}, CAFe \citep{yu2025cafe}, and RzenEmbed \citep{radford2021clip}; and reasoning-driven models including UME-R1 \citep{lan2025umer1}, TTE \citep{cui2025tte}, and Embed-RL \citep{jiang2026embedrl}. All methods are evaluated on MMEB-V2 \citep{meng2026vlm2vecv2} across Image, Video, and VisDoc modalities (Tab.~\ref{tab:main_results}).

In the MMEB-V2 comparison, Causal-R1 achieves the highest aggregate scores within the small- and medium-size groups, exceeding RIME-2B and PILOT-7B by $0.3$ and $0.5$ points, respectively. The 2B variant performs particularly well on image QA and grounding, video classification, and video retrieval. The 7B variant leads its group on image classification, image QA, and VisRAG. These advantages are task-dependent: PILOT retains stronger aggregate video performance, while GME remains slightly ahead on visual-document averages.

The MRMR results in Table~\ref{tab:reasoning_benchmark} show performance close to RIME, with a modest aggregate improvement of $0.2$ points. Gains are concentrated in knowledge and theorem retrieval, while contradiction tasks exhibit mixed changes, indicating that the aggregate improvement does not extend equally to every reasoning category.

\subsection{Ablation Studies}
\label{sec:ablation}
\begin{table}[t]
\centering
\caption{Ablation of CoT pruning and GRPO credit assignment on MMEB-V2.}
\label{tab:ablation_stage}
\small
\setlength{\tabcolsep}{3pt}
\renewcommand{\arraystretch}{1.05}
\begin{adjustbox}{max width=\linewidth}
\begin{tabular}{@{}lcccc@{}}
\toprule
Variant & Image & Video & VisDoc & All \\
\midrule
Standard SFT & 67.5 & 41.7 & 71.7 & 62.8 \\
SFT with Random Pruning & 65.5 & 37.7 & 71.0 & 60.8 \\
SFT with Causal Pruning & 67.6 & 41.8 & 71.7 & 62.9 \\
\midrule
SFT + Uniform-Credit GRPO & 68.8 & 44.5 & 69.7 & 63.5 \\
SFT + Random-Credit GRPO & 67.9 & 43.2 & 68.5 & 62.4 \\
SFT + Entropy-Aware GRPO & 68.4 & 44.0 & 69.2 & 63.0 \\
\rowcolor{oursblue}
\textbf{SFT + Causal-Credit GRPO} & 69.7 & 43.4 & 72.2 & \textbf{64.4} \\
\bottomrule
\end{tabular}
\end{adjustbox}
\end{table}

\noindent\textbf{Training stages.} The comparison in Table~\ref{tab:ablation_stage} follows the training pipeline from supervised initialization to reinforcement learning. During SFT, random CoT pruning degrades retrieval performance, whereas causal-guided pruning largely preserves it, consistent with refining supervision through redundancy removal rather than indiscriminate compression. Subsequent GRPO introduces retrieval-level feedback, with uniform credit assignment serving as the sequence-level optimization baseline. Starting from the same SFT checkpoint and holding rewards and training budgets fixed, we then examine how this feedback is distributed across tokens. Shuffling causal weights weakens performance despite preserving their distribution, highlighting token--weight correspondence as the relevant control. Entropy-aware weighting produces a smaller degradation, but predictive uncertainty remains an indirect proxy for representation utility. Intervention-guided credit instead grounds update strength in embedding sensitivity and achieves the strongest aggregate performance in this setting.

\begin{table}[t]
\centering
\caption{Query-encoding latency and MMEB-V2 performance. Accuracy denotes the aggregate benchmark score.}
\label{tab:efficiency}
\small
\setlength{\tabcolsep}{3pt}
\renewcommand{\arraystretch}{1.05}
\begin{tabular}{lcc}
\toprule
Method & Latency (s)$\downarrow$ & Accuracy (\%)$\uparrow$ \\
\midrule
UME-R1 & 459 & 60.1 \\
Standard SFT & 347 & 62.8 \\
\rowcolor{oursblue}
Causal-R1 & 291 & 64.4 \\
\bottomrule
\end{tabular}
\end{table}

\begin{figure*}[t]
\centering
\includegraphics[width=\textwidth]{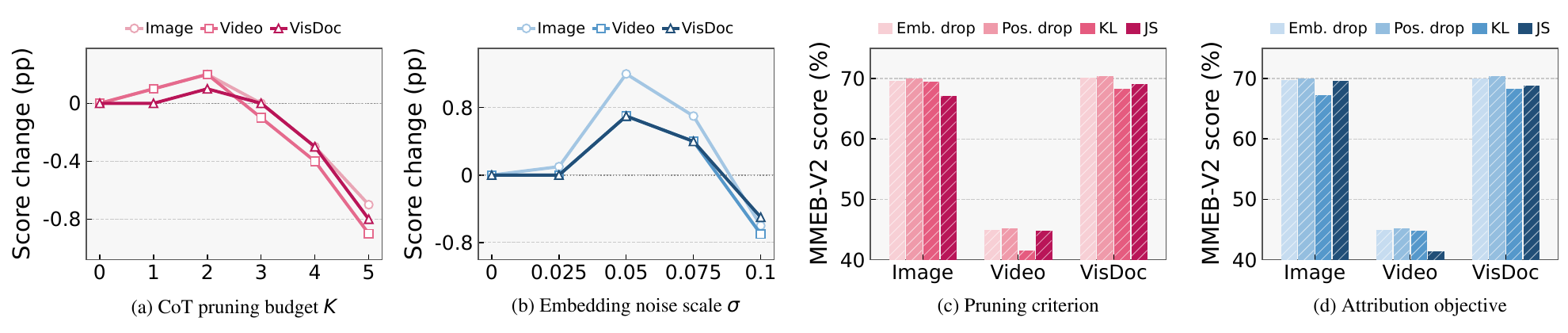}
\caption{Hyperparameter sensitivity and metric ablations on MMEB-V2: (a) pruning budget; (b) noise scale; (c) pruning criterion; (d) attribution objective.}
\label{fig:causal_analysis}
\begingroup
\setcounter{subfigure}{0}
\refstepcounter{subfigure}\label{fig:pruning_strength}
\refstepcounter{subfigure}\label{fig:noise_strength}
\refstepcounter{subfigure}\label{fig:pruning_metrics}
\refstepcounter{subfigure}\label{fig:grpo_metrics}
\endgroup
\end{figure*}

\noindent\textbf{Inference efficiency.}
Table~\ref{tab:efficiency} shows that Causal-R1 achieves a better quality--efficiency trade-off than UME-R1 and standard SFT, improving aggregate MMEB-V2 performance while reducing encoding time.

\noindent\textbf{Sensitivity to CoT pruning strength.}
We vary the maximum pruning budget $K$, fixing the scoring backbone, editing constraints, utility tolerance, and SFT training budget. Figure~\ref{fig:pruning_strength} reports changes relative to standard SFT at $K=0$. The curves show modest gains from removing a few steps, followed by degradation under larger budgets, illustrating the trade-off between reducing redundancy and retaining useful reasoning.

\noindent\textbf{Sensitivity to embedding perturbation.}
We vary $\sigma$ in $\epsilon\sim\mathcal{N}(0,\sigma^2 I/d)$, fixing the SFT initialization, retrieval rewards, credit-to-weight mapping, and rollout budget. At $\sigma=0$, we explicitly use unit token weights to recover Uniform-Credit GRPO. Figure~\ref{fig:noise_strength} illustrates near-baseline performance at low noise, improvements at moderate scales, and degradation under excessive perturbation.

\noindent\textbf{Metric choice for CoT pruning.}
Figure~\ref{fig:pruning_metrics} compares pruning criteria using final performance after SFT and identically configured GRPO. Positive-similarity drop performs best in this illustration, aligning step selection with positive-target verification and retrieval supervision. Embedding-similarity drop remains competitive, whereas KL/JS vary more across subsets and yield lower aggregate scores. These alternatives capture geometric or distributional changes without directly indicating whether masking improves or weakens positive alignment.

\noindent\textbf{Metric choice for causal credit assignment.}
In the illustrative comparison in Figure~\ref{fig:grpo_metrics}, positive-similarity drop performs best, while embedding-similarity drop remains competitive. KL/JS show greater variation across modalities and lower aggregate scores. This ordering is consistent with the retrieval objective: positive-similarity drop anchors attribution to target relevance, whereas geometric displacement and distributional shifts provide less direct measures of retrieval utility.

\begin{figure}[t]
\centering
\includegraphics[width=0.5\linewidth]{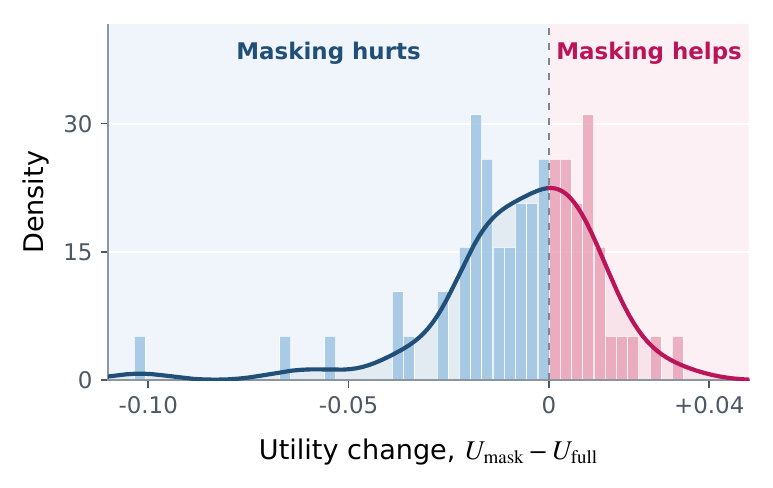}
\caption{Distribution of step-masking effects on target alignment, approximately reconstructed from the experimental scatterplot.}
\label{fig:step_mask_distribution}
\end{figure}

\noindent\textbf{Step-level reasoning utility.}
Figure~\ref{fig:step_mask_distribution} reveals heterogeneous step-level utility. Negative masking effects identify steps that support target alignment, whereas positive effects indicate that suppressing the step improves alignment. Many effects cluster near zero, suggesting limited conditional influence. These observations motivate pruning low-impact or potentially interfering steps, followed by constrained rewriting.

\section{Conclusion}
We presented Causal-R1 to address uneven CoT utility and coarse trajectory-level credit in multimodal embedding learning. Step-level attention interventions guide CoT pruning and rewriting, producing concise supervision that preserves target alignment for joint SFT. Building on this initialization, embedding perturbations and gradient attribution estimate token-level representation sensitivity and redistribute sequence advantages during GRPO, directing policy updates toward reasoning that influences the final representation. Experiments on MMEB-V2 and MRMR demonstrate improved retrieval quality, alongside reduced encoding latency. By grounding reasoning quality in its contribution to the final embedding, Causal-R1 enables concise, effective reasoning that strengthens multimodal representations with less computation.

\newpage
\bibliographystyle{plainnat}
\bibliography{paper}

\clearpage
\appendix
\section{Data}
\label{sec:data}
\label{sec:algo}

This section details the CoT compression procedure, data-refinement prompts, and final training-data composition. All embedding readouts are $\ell_2$-normalized. We define $U(C)=z_\theta^G(q,C)^\top z_\theta^D(d^+)$ and use $L(C)$ to count reasoning tokens with the backbone tokenizer.

\subsection{Causal-Driven CoT Compression}
\label{sec:algo_compression}

Algorithm~\ref{alg:compression} uses the original step-masking scores only to order proposals. Masking blocks attention from subsequent positions to the designated step across all language-model layers and heads, while preserving sequence length and the remaining text. This score is evaluated on the fixed supervised trace, without resampling a continuation. Each edited chain is independently re-encoded with the original SFT preprocessing. Both direct deletions and locally repaired proposals must strictly reduce reasoning length and satisfy the same utility bound against the fixed original chain.

\begin{algorithm}[!ht]
\caption{Causal-Driven CoT Compression}
\label{alg:compression}
\begin{algorithmic}[1]
\Require Frozen backbone $\theta$; query $q$; positive $d^+$; segmented CoT $C=(s_1,\ldots,s_T)$; tolerance $\varepsilon\geq0$; accepted-deletion budget $K\geq0$
\State Cache $z_\theta^D(d^+)$; $u_0\gets U(C)$
\For{$t=1$ \textbf{to} $T$}
    \State $\Delta_t^{\mathrm{mask}}\gets u_0-U(C;\operatorname{mask}(s_t))$
\EndFor
\State $\mathcal O\gets\operatorname{argsort}_t\Delta_t^{\mathrm{mask}}$ (ascending)
\State $\widetilde C\gets C$; $k\gets0$
\For{each original step identity $t\in\mathcal O$}
    \If{$k<K$ and step $t$ is still present in $\widetilde C$}
        \State $C'\gets\operatorname{delete}(\widetilde C,t)$
        \If{deletion disrupts references or discourse}
            \State $C'\gets\operatorname{LocalRepair}(q,\widetilde C,C',t)$
        \EndIf
        \If{$L(C')<L(\widetilde C)$ and $\operatorname{ValidEdit}(\widetilde C,C',t)$}
            \State $u'\gets U(C')$ \Comment{full-chain re-encoding}
            \If{$u'\geq u_0-\varepsilon$}
                \State $\widetilde C\gets C'$; $k\gets k+1$
                \State Update retained step spans and identities
            \EndIf
        \EndIf
    \EndIf
\EndFor
\State\Return $\widetilde C$
\end{algorithmic}
\end{algorithm}

$\operatorname{LocalRepair}$ uses the frozen backbone to repair only the spans adjacent to the deletion. $\operatorname{ValidEdit}$ requires well-formed, coherent reasoning, unchanged non-reasoning inputs and markers, preserved retained facts and order, and no new facts or restoration of deleted content. A failed repair or invalid proposal is rejected. Retained step identities are tracked through local edits; scores are not recomputed. Rejection leaves the accepted chain unchanged. Consequently, every accepted state satisfies $U(\widetilde C)\geq u_0-\varepsilon$, without accumulating a separate tolerance for each edit. This bounds positive-alignment loss on the refinement pair; it does not guarantee unchanged retrieval ranks or downstream benchmark scores.

\subsection{Data Refinement Prompts}
\label{sec:prompts}
We use the following instruction for local repair after deleting a reasoning step. \texttt{TARGET} denotes the remaining reasoning chain supplied to the editor.
\begin{quote}
\small\ttfamily
Repair only local transitions/pronouns in TARGET after pruning. Preserve its factual claims. Do not reconstruct deleted information.
\end{quote}

\subsection{Final Training-Data Composition}
\label{sec:stats}
Table~\ref{tab:data_stats} lists the final number of training pairs and the query--target modality for each data source. The table reports retained counts only.

\begin{table*}[!t]
\centering
\caption{Final training-data composition. Counts refer to retained training pairs; modality denotes the query--target mapping.}
\label{tab:data_stats}
\small
\setlength{\tabcolsep}{10pt}
\begin{tabular}{lr l}
\toprule
Dataset & Final count & Modality \\
\midrule
\rowcolor{oursblue}\multicolumn{3}{l}{\textit{Image-based (MMEB-Train)}} \\
A-OKVQA & 15,304 & Text-Image $\rightarrow$ Text \\
CIRR & 22,189 & Text-Image $\rightarrow$ Text-Image \\
ChartQA & 25,479 & Text-Image $\rightarrow$ Text \\
DocVQA & 37,049 & Text-Image $\rightarrow$ Text \\
HatefulMemes & 7,352 & Text-Image $\rightarrow$ Text \\
ImageNet-1K & 43,607 & Text-Image $\rightarrow$ Text \\
InfographicsVQA & 21,059 & Text-Image $\rightarrow$ Text \\
MSCOCO & 23,417 & Text-Image $\rightarrow$ Text-Image \\
MSCOCO-i2t & 44,630 & Text-Image $\rightarrow$ Text \\
MSCOCO-t2i & 43,229 & Text $\rightarrow$ Text-Image \\
N24News & 40,960 & Text-Image $\rightarrow$ Text \\
NIGHTS & 12,615 & Text-Image $\rightarrow$ Text-Image \\
OK-VQA & 8,022 & Text-Image $\rightarrow$ Text \\
SUN397 & 18,879 & Text-Image $\rightarrow$ Text \\
VOC2007 & 6,456 & Text-Image $\rightarrow$ Text \\
Visual7W & 44,382 & Text-Image $\rightarrow$ Text \\
VisDial & 39,557 & Text $\rightarrow$ Text-Image \\
VisualNews-i2t & 41,177 & Text-Image $\rightarrow$ Text \\
VisualNews-t2i & 39,823 & Text $\rightarrow$ Text-Image \\
WebQA & 12,978 & Text $\rightarrow$ Text-Image \\
\rowcolor{oursblue}\multicolumn{3}{l}{\textit{Video-based (LLaVA-Hound)}} \\
Caption Retrieval & 232,044 & Video $\rightarrow$ Text \\
Video QA & 207,829 & Video-Text $\rightarrow$ Text \\
Video Retrieval & 244,327 & Text $\rightarrow$ Video \\
\rowcolor{oursblue}\multicolumn{3}{l}{\textit{Document-based}} \\
ViDoRe & 90,415 & Text-Image $\rightarrow$ Text \\
VisRAG & 81,086 & Text $\rightarrow$ Image \\
\midrule
\textbf{Image-based} & \textbf{548,164} & Image-centric \\
\textbf{Video-based} & \textbf{684,200} & Video-centric \\
\textbf{Document-based} & \textbf{171,501} & Document-centric \\
\textbf{Total} & \textbf{1,403,865} & Multimodal \\
\bottomrule
\end{tabular}
\end{table*}

\newcommand{\genemb}{\texttt{<gen\_emb>}}
\newcommand{\discemb}{\texttt{<disc\_emb>}}
\newcommand{\sg}[1]{\operatorname{sg}\!\left(#1\right)}
\newcommand{\norm}{\operatorname{norm}}

\section{Training Parameters}
\label{sec:impl}
\label{sec:hyper}

\subsection{CoT Compression}
We use a frozen SFT-initialized backbone to score and verify edits. Step interventions mask attention across all language-model layers and heads. The positive-alignment tolerance is $\varepsilon=0.005$, and the budget permits at most $K=8$ accepted deletions per trace. Original mask scores determine a single ascending-order scan. Local rewriting repairs only neighboring spans, preserves retained facts and order, and introduces no new facts. Every accepted proposal must shorten the reasoning and satisfy the fixed-reference utility constraint in Algorithm~\ref{alg:compression}.

\subsection{Joint Supervised Fine-Tuning}
We use Qwen2-VL-2B-Instruct and Qwen2-VL-7B-Instruct as backbones. Joint SFT runs for one epoch on the retained multimodal pairs in Table~\ref{tab:data_stats}, using AdamW with a learning rate of $5\times10^{-5}$, an effective batch size of 512, a cosine learning-rate schedule, and a warmup ratio of 0.03. The loss weights are $\lambda_D=\lambda_G=\lambda_{\mathrm{CoT}}=1.0$, with contrastive temperature $\tau=0.02$. The maximum sequence length is 12,288 tokens, and the image pixel budget ranges from 768 to 2,359,296. We uniformly sample eight frames per video. Training uses bfloat16, DeepSpeed ZeRO-3, and gradient checkpointing; the vision encoder is frozen.

\subsection{Causal-Credit GRPO}
GRPO runs for one epoch on approximately 15K samples, equally drawn from image, video, and visual-document tasks. We sample $G=8$ responses per input with temperature 1.0 and a maximum generation length of 1,024 tokens. The learning rate is $10^{-6}$, with a per-device batch size of eight and two gradient-accumulation steps. The lower and upper clipping thresholds are $(\epsilon_l,\epsilon_h)=(0.2,0.28)$, and the KL coefficient is $\beta=0.04$. We use noise scale $\sigma=0.05$ and gradient$\times$input attribution. Credit weights are normalized to mean one over eligible positions and detached before policy optimization. Experiments use 16 A800 GPUs.

\subsection{Reward Definitions}
\label{sec:reward}
For one encoding direction, let $S^+$ and $S^-$ be nonempty sets of fixed, normalized positive and negative target embeddings. Define their arithmetic means as $\bar d^+=|S^+|^{-1}\sum_{s\in S^+}s$ and $\bar d^-=|S^-|^{-1}\sum_{s\in S^-}s$; these mean vectors are not renormalized. For a sampled response $o_i$, the format reward is
\begin{equation}
R_{\mathrm{fmt}}(o_i)=\mathbf 1[\operatorname{ValidFormat}(o_i)],
\end{equation}
where format validity is determined by the output parser. The positive--negative separation reward is
\begin{equation}
R_{\mathrm{gap}}(o_i)=z_\theta^G(q,o_i)^\top(\bar d^+-\bar d^-).
\label{eq:gap_reward}
\end{equation}
The process bonus compares this generative gap against the direct-embedding gap using the same fixed candidate representations:
\begin{equation}
R_{\mathrm{proc}}(o_i)=\mathbf 1[R_{\mathrm{gap}}(o_i)>z_\theta^D(q)^\top(\bar d^+-\bar d^-)].
\label{eq:proc}
\end{equation}
The total reward is the unweighted sum
\begin{equation}
R(o_i)=R_{\mathrm{fmt}}(o_i)+R_{\mathrm{gap}}(o_i)+R_{\mathrm{proc}}(o_i).
\label{eq:total_reward}
\end{equation}
All three coefficients are one. The strict inequality gives no process bonus when the two gaps are equal. These three terms provide format, retrieval-separation, and direct-to-generative improvement signals, respectively. Rewards are held fixed during the corresponding policy update and group-normalized to obtain sequence advantages. The same definitions apply after swapping the query and target directions.

\subsection{Optimization Procedure}
\label{sec:algo_grpo}

Algorithm~\ref{alg:grpo} describes one update for one encoding direction. Responses are sampled from the frozen rollout policy $\pi_{\mathrm{old}}$. Rewards and target embeddings are held fixed during the update. A differentiable teacher-forced replay of each sampled trajectory, with its original multimodal inputs, provides the final embedding and the token-input embeddings needed for attribution.

Let $\mathcal V_i$ contain valid generated positions before $\genemb$, excluding $\discemb$, and let $N_i=|\mathcal V_i|$. We use mean-one normalization on these positions; other generated positions retain unit weights. Constant attribution scores retain uniform weights, as specified in the main paper. The numerical stabilizer $\delta>0$ prevents division by zero in advantage normalization.

\begin{algorithm}[!ht]
\caption{Causal-Credit GRPO (one direction, one update)}
\label{alg:grpo}
\begin{algorithmic}[1]
\Require Current policy $\pi_\theta$; frozen rollout/reference policies $\pi_{\mathrm{old}},\pi_{\mathrm{ref}}$; input $x$; fixed normalized target embeddings $S^+,S^-$; group size $G$; noise scale $\sigma$; stabilizer $\delta>0$
\State Sample $\{o_i\}_{i=1}^G$ from $\pi_{\mathrm{old}}(\cdot\mid x)$
\State Compute and detach rewards $\{R_i\}_{i=1}^G$ using the retrieval reward in Sec.~\ref{sec:reward}
\State $\mu_R\gets\operatorname{mean}_iR_i$; $s_R\gets\operatorname{std}_iR_i$
\State $A_i\gets\sg{(R_i-\mu_R)/\max(s_R,\delta)}$ for all $i$
\State $\bar d^+\gets\sg{\operatorname{mean}(S^+)}$
\For{$i=1$ \textbf{to} $G$}
    \State Initialize $w_{i,t}\gets1$ at every generated position
    \If{$\sigma>0$ and $N_i>0$}
        \State Replay $(x,o_i)$ with gradients enabled to obtain $z_i$ and $\{e_{i,t}\}$
        \State Sample $\epsilon_i\sim\mathcal N(0,\sigma^2I/d)$
        \State $\widetilde z_i\gets\norm(z_i+\epsilon_i)$
        \State $\Delta_i\gets\sg{z_i^\top\bar d^+}-\widetilde z_i^\top\bar d^+$
        \For{$t\in\mathcal V_i$}
            \State $c_{i,t}\gets\left|\langle\nabla_{e_{i,t}}\Delta_i,e_{i,t}\rangle\right|$
        \EndFor
        \If{scores $\{c_{i,t}:t\in\mathcal V_i\}$ are finite and nonconstant}
            \State $\bar c_i\gets N_i^{-1}\sum_{t\in\mathcal V_i}c_{i,t}$
            \State $w_{i,t}\gets c_{i,t}/\bar c_i$ for $t\in\mathcal V_i$
        \EndIf
    \EndIf
    \State Detach all $w_{i,t}$ before policy optimization
\EndFor
\State Compute current-to-old policy ratios and reference-policy KL on valid generated positions
\State Minimize the weighted clipped GRPO loss in Eq.~(9) of the main paper, with $A_i$ and $w_{i,t}$ fixed
\end{algorithmic}
\end{algorithm}

For every nonempty $\mathcal V_i$, the weights satisfy $N_i^{-1}\sum_{t\in\mathcal V_i}w_{i,t}=1$ and $w_{i,t}\geq0$. Thus, the mean token advantage is preserved and its sign is not reversed. This normalization does not imply an unchanged parameter-gradient direction or norm. Absolute gradient$\times$input scores measure local sensitivity, rather than signed token utility or a token-deletion effect; the sequence advantage supplies the update sign. Attribution weights are detached, so policy optimization does not differentiate through the attribution computation. At $\sigma=0$, we explicitly use unit weights to recover Uniform-Credit GRPO. The same procedure is applied in both query and target directions, holding the opposite-side representations fixed for each direction and averaging the two policy losses.

\section{Experimental Results}
\label{sec:full}

\subsection{Per-Task Results on MMEB-V2}
\label{sec:full_v2}
We use Hit@1 for image and video tasks and NDCG@5 for visual-document tasks. Table~\ref{tab:detailed_v2} reports all 78 tasks in one table, grouped into 36 image, 18 video, and 24 visual-document tasks.

\begin{table*}[p]
\centering
\caption{Per-dataset scores on MMEB-V2 (78 tasks). Image and video tasks use Hit@1, and visual-document tasks use NDCG@5.}
\label{tab:detailed_v2}
\scriptsize
\renewcommand{\arraystretch}{0.86}
\setlength{\tabcolsep}{2.2pt}
\setlength{\aboverulesep}{0pt}
\setlength{\belowrulesep}{0pt}
\begin{adjustbox}{max width=\textwidth,max totalheight=0.94\textheight,keepaspectratio}
\begin{tabular}{lccccccccc}
\toprule
& ColPali & GME & VLM2Vec & VLM2Vec-V2 & UME-R1 & UME-R1 & Embed-RL & Causal-R1$^{\mathrm{S}}$ & Causal-R1$^{\mathrm{S}}$ \\
Dataset & v1.3 & 7B & 7B & 2B & 2B & 7B & 4B & 2B & 7B \\
\midrule
\multicolumn{10}{l}{\textit{Image (36 tasks)}} \\
ImageNet-1K & 42.4 & 64.6 & 80.1 & 80.8 & 75.3 & 80.4 & 79.5 & 79.5 & 81.7 \\
N24News & 25.5 & 50.5 & 79.7 & 72.9 & 83.2 & 82.3 & 48.3 & 85.8 & 84.6 \\
HatefulMemes & 50.6 & 53.6 & 69.7 & 56.3 & 75.2 & 79.0 & 66.2 & 77.5 & 81.5 \\
VOC2007 & 69.8 & 80.3 & 80.7 & 85.0 & 80.0 & 90.8 & 79.5 & 84.5 & 91.9 \\
SUN397 & 56.1 & 69.5 & 77.4 & 71.0 & 79.4 & 80.3 & 79.2 & 83.1 & 83.3 \\
Place365 & 27.5 & 39.1 & 37.4 & 35.9 & 42.6 & 46.8 & 43.1 & 45.6 & 47.3 \\
ImageNet-A & 14.9 & 41.2 & 58.1 & 47.4 & 50.4 & 53.9 & 58.1 & 52.5 & 56.1 \\
ImageNet-R & 64.6 & 83.9 & 73.9 & 89.3 & 88.7 & 90.1 & 88.2 & 93.4 & 91.5 \\
ObjectNet & 45.6 & 69.0 & 40.1 & 65.2 & 52.0 & 42.3 & 75.4 & 56.0 & 43.1 \\
Country211 & 6.0 & 24.8 & 29.8 & 30.2 & 23.4 & 25.0 & 19.4 & 26.1 & 27.6 \\
OK-VQA & 9.4 & 33.2 & 56.8 & 51.5 & 62.4 & 71.7 & 67.3 & 65.4 & 74.6 \\
A-OKVQA & 6.6 & 21.0 & 47.3 & 43.6 & 51.1 & 58.7 & 59.3 & 54.9 & 59.4 \\
DocVQA & 11.3 & 41.4 & 89.7 & 90.1 & 92.2 & 93.8 & 94.3 & 96.5 & 95.3 \\
InfographicsVQA & 5.0 & 20.3 & 60.0 & 58.8 & 67.7 & 79.2 & 77.5 & 70.2 & 81.3 \\
ChartQA & 5.7 & 17.8 & 56.9 & 47.4 & 64.9 & 75.1 & 80.9 & 67.6 & 76.3 \\
Visual7W & 6.1 & 22.2 & 52.7 & 52.9 & 54.1 & 55.2 & 55.3 & 58.2 & 57.6 \\
ScienceQA & 16.3 & 28.0 & 38.5 & 38.2 & 42.7 & 53.7 & 61.6 & 47.2 & 56.3 \\
VizWiz & 27.6 & 39.0 & 39.9 & 43.3 & 46.8 & 51.6 & 56.2 & 48.9 & 52.6 \\
GQA & 8.3 & 76.9 & 55.1 & 64.9 & 67.3 & 69.3 & 68.5 & 70.5 & 69.8 \\
TextVQA & 18.8 & 46.8 & 71.6 & 72.2 & 78.6 & 83.5 & 84.3 & 82.2 & 86.6 \\
VisDial & 41.2 & 60.8 & 81.9 & 82.7 & 76.6 & 80.7 & 84.9 & 80.5 & 82.7 \\
CIRR & 8.2 & 54.9 & 51.1 & 57.5 & 53.7 & 55.3 & 61.2 & 56.6 & 56.9 \\
VisualNews\_t2i & 50.1 & 79.7 & 80.5 & 74.5 & 71.7 & 76.8 & 73.7 & 74.1 & 79.5 \\
VisualNews\_i2t & 47.6 & 83.6 & 81.2 & 78.2 & 74.2 & 82.0 & 73.9 & 78.6 & 82.7 \\
MSCOCO\_t2i & 59.2 & 71.2 & 77.2 & 75.3 & 75.1 & 78.3 & 78.9 & 78.6 & 79.3 \\
MSCOCO\_i2t & 49.9 & 57.7 & 73.9 & 71.4 & 68.9 & 71.4 & 76.3 & 72.2 & 73.8 \\
NIGHTS & 65.5 & 67.6 & 67.6 & 68.6 & 67.2 & 68.1 & 66.4 & 69.8 & 70.3 \\
WebQA & 53.8 & 91.4 & 88.3 & 90.6 & 90.0 & 90.9 & 90.5 & 94.2 & 92.1 \\
FashionIQ & 5.9 & 37.8 & 17.1 & 19.5 & 17.1 & 23.4 & 31.9 & 21.1 & 23.9 \\
Wiki-SS-NQ & 80.5 & 78.2 & 62.3 & 66.9 & 62.0 & 72.5 & 69.6 & 64.7 & 75.4 \\
OVEN & 50.0 & 75.1 & 66.5 & 64.3 & 66.9 & 71.4 & 60.7 & 69.1 & 73.2 \\
EDIS & 64.7 & 96.0 & 85.7 & 84.1 & 88.0 & 92.0 & 87.4 & 92.6 & 93.6 \\
MSCOCO (GD) & 36.7 & 31.4 & 75.7 & 67.1 & 69.5 & 72.7 & 93.6 & 73.3 & 75.3 \\
RefCOCO & 64.5 & 60.9 & 87.6 & 87.1 & 83.3 & 91.4 & 95.9 & 86.3 & 92.2 \\
RefCOCO-Matching & 3.9 & 78.4 & 84.6 & 85.8 & 84.4 & 91.1 & 88.0 & 88.8 & 92.4 \\
Visual7W-Pointing & 56.1 & 66.5 & 81.0 & 69.2 & 71.5 & 84.2 & 87.9 & 73.9 & 86.3 \\
\midrule
\multicolumn{10}{l}{\textit{Video (18 tasks)}} \\
K700 & 23.4 & 39.7 & 35.5 & 38.0 & 35.8 & 42.8 & 56.8 & 36.4 & 44.8 \\
SmthSmthV2 & 25.1 & 30.6 & 32.1 & 42.8 & 44.1 & 50.4 & 59.5 & 46.5 & 51.2 \\
HMDB51 & 24.8 & 47.9 & 42.2 & 40.9 & 54.4 & 58.3 & 60.1 & 56.3 & 58.6 \\
UCF101 & 49.4 & 54.7 & 61.8 & 60.0 & 67.2 & 70.0 & 78.5 & 68.3 & 72.5 \\
Breakfast & 10.9 & 14.3 & 23.8 & 14.8 & 20.1 & 21.5 & 33.0 & 22.9 & 23.2 \\
MVBench & 33.7 & 46.6 & 28.5 & 33.7 & 49.9 & 58.2 & 55.9 & 50.1 & 59.3 \\
Video-MME & 30.6 & 39.2 & 27.8 & 30.7 & 41.7 & 47.3 & 50.5 & 42.6 & 49.5 \\
NExTQA & 35.2 & 53.6 & 20.3 & 20.9 & 59.9 & 69.6 & 58.2 & 62.0 & 70.2 \\
EgoSchema & 38.4 & 46.8 & 21.8 & 34.0 & 45.4 & 52.4 & 52.8 & 47.1 & 52.5 \\
ActivityNetQA & 51.3 & 65.6 & 51.4 & 52.3 & 57.8 & 76.0 & 74.4 & 59.1 & 78.7 \\
DiDeMo & 22.8 & 26.4 & 29.3 & 30.4 & 32.4 & 40.0 & 46.8 & 32.8 & 41.9 \\
MSR-VTT & 17.6 & 31.8 & 34.5 & 28.3 & 34.3 & 38.9 & 46.2 & 36.8 & 39.8 \\
MSVD & 45.4 & 49.7 & 46.7 & 48.1 & 55.4 & 60.8 & 65.8 & 57.3 & 61.8 \\
VATEX & 16.7 & 24.9 & 25.5 & 26.5 & 29.9 & 32.6 & 43.4 & 30.8 & 34.4 \\
YouCook2 & 5.3 & 9.1 & 9.0 & 10.6 & 12.7 & 18.5 & 23.3 & 13.4 & 20.8 \\
QVHighlight & 19.9 & 59.5 & 57.7 & 49.4 & 57.5 & 54.9 & 73.6 & 59.7 & 55.4 \\
Charades-STA & 29.0 & 14.0 & 19.8 & 20.2 & 20.4 & 21.9 & 25.0 & 22.2 & 23.0 \\
MomentSeeker & 27.6 & 37.4 & 39.3 & 40.8 & 41.2 & 41.1 & 49.9 & 42.3 & 42.6 \\
\midrule
\multicolumn{10}{l}{\textit{VisDoc (24 tasks)}} \\
ViDoRe\_arxivqa & 81.7 & 86.9 & 60.2 & 80.6 & 73.9 & 73.6 & 88.7 & 83.3 & 80.7 \\
ViDoRe\_docvqa & 56.6 & 57.5 & 34.7 & 44.9 & 37.9 & 41.1 & 47.5 & 45.8 & 50.2 \\
ViDoRe\_infovqa & 84.9 & 91.6 & 70.4 & 83.7 & 76.2 & 80.8 & 86.9 & 83.7 & 89.3 \\
ViDoRe\_tabfquad & 86.9 & 94.6 & 78.2 & 89.2 & 86.1 & 90.2 & 94.7 & 96.0 & 97.9 \\
ViDoRe\_tatdqa & 70.9 & 74.1 & 27.6 & 43.8 & 40.6 & 46.7 & 54.8 & 49.7 & 55.9 \\
ViDoRe\_shiftproject & 75.1 & 96.8 & 38.6 & 60.8 & 66.8 & 65.0 & 69.0 & 75.0 & 72.0 \\
ViDoRe\_artificial\_intelligence & 95.7 & 99.6 & 67.7 & 88.5 & 85.9 & 89.5 & 91.6 & 94.3 & 97.0 \\
ViDoRe\_energy & 94.7 & 95.3 & 60.4 & 86.5 & 83.3 & 85.7 & 88.1 & 92.3 & 94.4 \\
ViDoRe\_government\_reports & 93.6 & 98.8 & 61.8 & 85.0 & 82.6 & 89.8 & 90.7 & 92.1 & 98.7 \\
ViDoRe\_healthcare\_industry & 95.9 & 99.3 & 69.9 & 92.2 & 90.8 & 94.3 & 90.4 & 98.5 & 99.2 \\
ViDoRe\_esg\_reports\_human\_labeled\_v2 & 51.3 & 63.4 & 6.8 & 45.6 & 50.2 & 50.4 & 59.8 & 57.7 & 58.7 \\
ViDoRe\_biomedical\_lectures\_v2\_multilingual & 54.7 & 49.5 & 5.1 & 44.3 & 46.2 & 50.7 & 50.1 & 55.9 & 58.6 \\
ViDoRe\_economics\_reports\_v2\_multilingual & 49.0 & 54.2 & 13.9 & 43.0 & 45.7 & 57.8 & 53.9 & 54.5 & 64.5 \\
ViDoRe\_esg\_reports\_v2\_multilingual & 52.9 & 55.4 & 11.9 & 46.6 & 42.7 & 43.2 & 49.7 & 51.1 & 52.5 \\
VisRAG\_ArxivQA & 80.9 & 87.4 & 52.6 & 76.9 & 74.3 & 80.5 & 86.9 & 81.6 & 89.2 \\
VisRAG\_ChartQA & 72.3 & 86.1 & 57.7 & 83.7 & 86.0 & 85.0 & 88.5 & 95.9 & 92.3 \\
VisRAG\_MP-DocVQA & 82.0 & 89.7 & 60.6 & 88.1 & 75.6 & 83.4 & 79.3 & 84.8 & 91.1 \\
VisRAG\_SlideVQA & 85.1 & 92.6 & 54.7 & 84.1 & 87.1 & 91.5 & 92.6 & 95.1 & 99.8 \\
VisRAG\_InfoVQA & 83.5 & 88.6 & 66.0 & 82.3 & 84.4 & 89.2 & 89.6 & 92.6 & 98.4 \\
VisRAG\_PlotQA & 79.3 & 76.5 & 62.7 & 75.9 & 68.0 & 72.7 & 72.4 & 77.0 & 79.5 \\
ViDoSeek-page & 38.1 & 32.6 & 16.3 & 29.1 & 21.2 & 21.3 & 84.4 & 30.8 & 28.9 \\
ViDoSeek-doc & 87.5 & 90.3 & 69.4 & 79.0 & 75.9 & 75.3 & 82.4 & 83.5 & 83.8 \\
MMLongBench-page & 27.1 & 36.9 & 0.4 & 15.8 & 11.9 & 12.3 & 51.0 & 20.4 & 21.3 \\
MMLongBench-doc & 80.4 & 85.2 & 28.8 & 63.0 & 39.7 & 41.3 & 50.7 & 48.4 & 48.5 \\
\midrule
\bottomrule
\end{tabular}
\end{adjustbox}
\end{table*}

\clearpage
\onecolumn
\nolinenumbers
\subsection{Qualitative Analysis}
\begin{multicols}{2}
\label{sec:qualitative}

The supplied cases on pages~\pageref{case:mscoco} and~\pageref{case:nights} illustrate compression under a frozen SFT scoring backbone (\texttt{0824-RIME-2B-SFT}). They report original and pruned reasoning in full, together with reasoning-token counts and positive-target cosine similarities. The displayed difference is $U(C)-U(\widetilde C)$ after actual pruning, rather than a step-masking score. Negative values therefore indicate improved positive alignment. These cases concern offline data refinement, not the final GRPO checkpoint.

\paragraph{Case 1: MSCOCO motorcycle grounding.}
For sample \texttt{P\_MSCOCO\_98\_85bad120}, removing steps 0 and 2 reduces the reasoning from 79 to 41 tokens, a reduction of 38 tokens ($48.1\%$). Positive-target cosine similarity increases from 0.82550 to 0.83163, giving $U(C)-U(\widetilde C)=-0.00613$. The retained steps describe protective gear and the sky, while the deleted steps explicitly mention the motorcycle and stunt. Thus, the result should not be read as evidence that the edited text is a better standalone explanation of the target object. Rather, the reasoning-conditioned embedding still has access to the original query image and instruction; the additional textual descriptions are not required to preserve positive alignment for this particular pair. This example illustrates why semantic relevance alone does not determine the conditional utility of a reasoning step.

\paragraph{Case 2: NIGHTS interior-image retrieval.}
For sample \texttt{P\_NIGHTS\_18\_dcc7fd1e}, removing steps 0 and 3 reduces reasoning from 87 to 47 tokens, a reduction of 40 tokens ($46.0\%$). Positive-target cosine similarity increases from 0.80025 to 0.80405, corresponding to $U(C)-U(\widetilde C)=-0.00380$. The pruned chain retains floor reflections, chandelier appearance, wall colors, and trim, while removing the broad room description and the conjecture about possible event use. A broad aesthetic summary also remains, showing that the retained text is not determined by a fixed rule that removes every generic statement. The observed gain is specific to the encoded pair and edited context.

\paragraph{Scope and visual provenance.}
Both displayed edits are direct deletions: the retained steps are reproduced verbatim, so these examples do not independently validate local rewriting. Both shorten the reasoning and improve the recorded utility, satisfying the length and positive-alignment conditions. Neither case reports candidate rankings, negative-target similarities, or individual masking scores; consequently, the examples do not establish improved retrieval rank or validate the step-ordering mechanism on their own. As disclosed in the supplied PDFs, the visual panels are AI-assisted watermark-cleaned illustrations, whereas the reported metrics were computed on the original inputs. We preserve that distinction when reproducing the case pages.

\paragraph{Token-level credit allocation.}
Page~\pageref{case:credit} reproduces three supplied qualitative examples. In the memorandum case, the explicit date strings, including \texttt{10/10/2010} and \texttt{October}, receive stronger displayed highlights than much of the surrounding description. In the imports case, the value \texttt{30\%} is strongly highlighted in both the chart description and the answer. In the lunch-break case, emphasis also appears on the low-information assessment and the absence of evidence needed to infer a time. These patterns illustrate nonuniform attribution across evidence descriptions, answer content, and uncertainty statements. Structural headings are also prominently highlighted, so the visualization does not establish that attribution is confined to task-specific facts.

The supplied PDF remaps the relative intensities visible in screenshots: token boundaries and shades are approximate, and numerical credit weights were not provided. The panels therefore illustrate qualitative variation, not calibrated values of $w_{i,t}$. Neither sequence advantages nor update magnitudes are available, so color intensity alone cannot establish an update's sign or quantify its training effect. We retain the original disclosure and do not infer numerical weights from the shades.

\end{multicols}
\clearpage
\thispagestyle{plain}
\label{case:mscoco}
\begin{center}
\includegraphics[width=\textwidth,height=0.95\textheight,keepaspectratio]{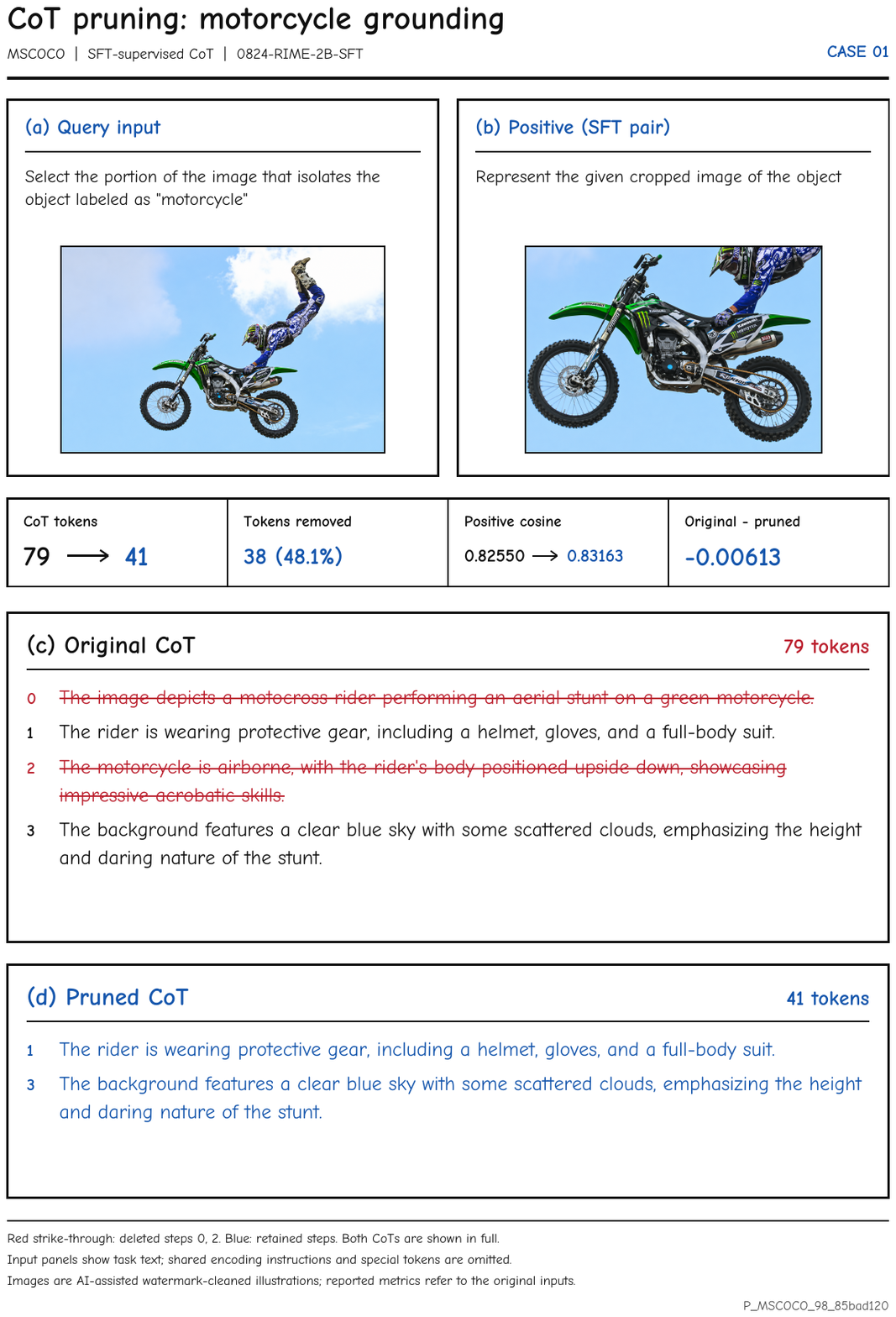}
\end{center}
\clearpage
\thispagestyle{plain}
\label{case:nights}
\begin{center}
\includegraphics[width=\textwidth,height=0.95\textheight,keepaspectratio]{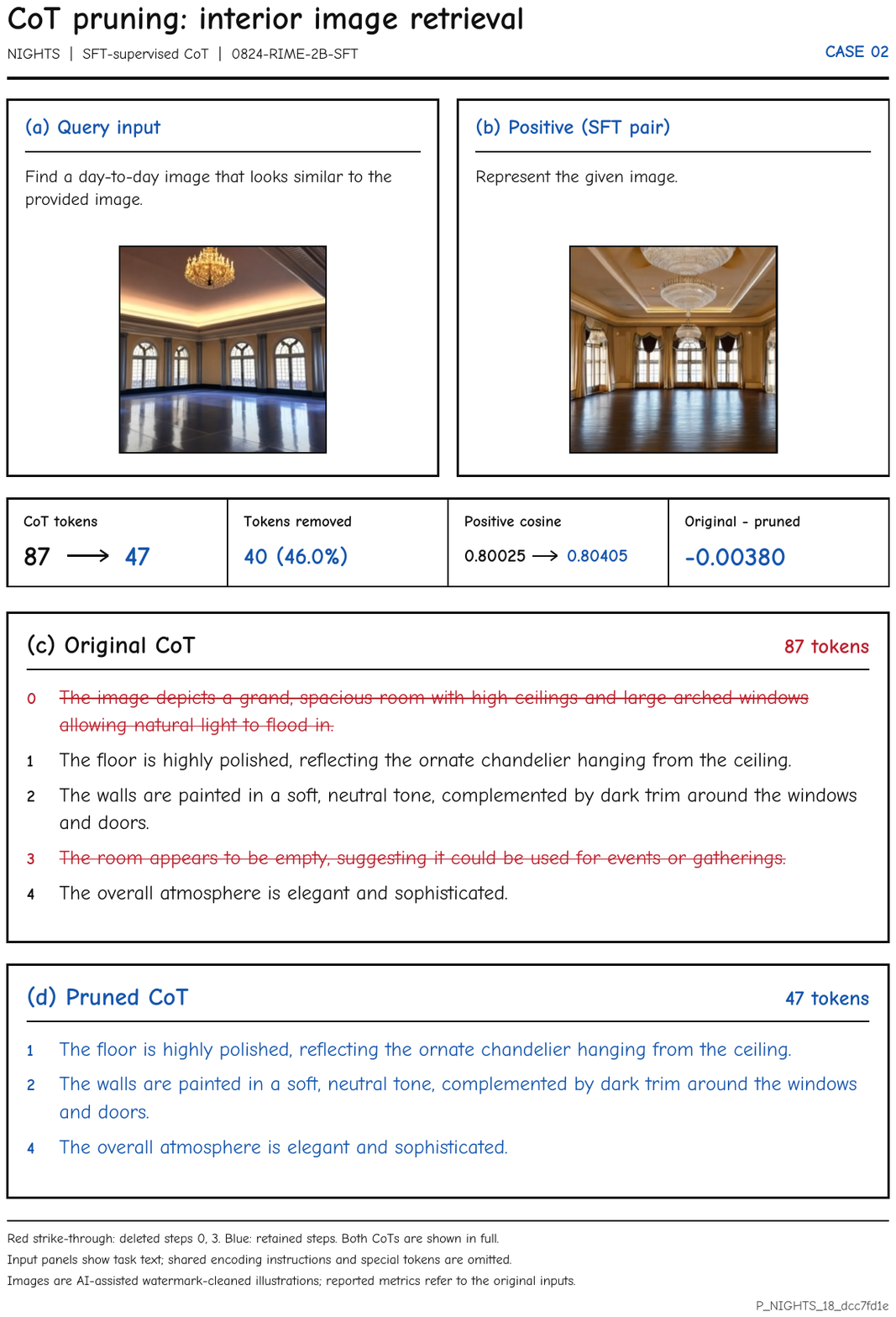}
\end{center}

\clearpage
\thispagestyle{plain}
\label{case:credit}
\begin{center}
\includegraphics[width=\textwidth,height=0.95\textheight,keepaspectratio]{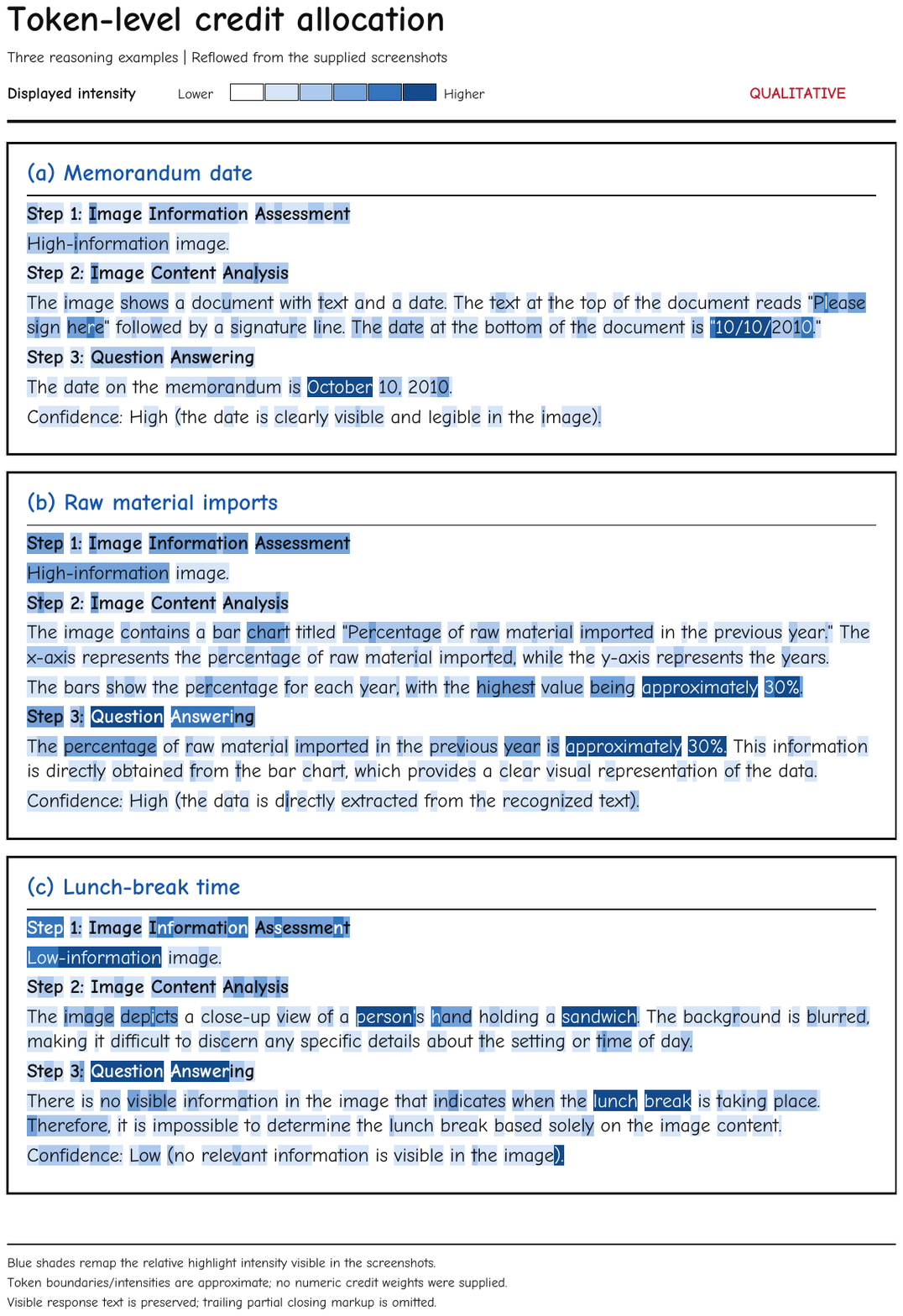}
\end{center}

\end{document}